\pdfoutput=1
\documentclass{article}

    \PassOptionsToPackage{numbers, compress}{natbib}

\usepackage[main, final]{neurips_2026}

\usepackage[utf8]{inputenc} %
\usepackage[T1]{fontenc}    %
\usepackage[pagebackref=true,colorlinks,citecolor=brown]{hyperref}
\usepackage{url}            %
\usepackage{booktabs}       %
\usepackage{amsmath}        %
\usepackage{amsfonts}       %
\usepackage{nicefrac}       %
\usepackage{microtype}      %
\usepackage{xcolor}         %
\usepackage{graphicx}
\usepackage{wrapfig}
\usepackage{multirow}
\usepackage{capt-of}
\usepackage{algorithm}
\usepackage{algpseudocode}
\makeatletter
\renewcommand{\section}{\@startsection{section}{1}{\z@}{-1.4ex \@plus -0.4ex \@minus -0.2ex}{0.9ex \@plus 0.2ex \@minus 0.1ex}{\large\bf\raggedright}}
\renewcommand{\subsection}{\@startsection{subsection}{2}{\z@}{-1.2ex \@plus -0.4ex \@minus -0.2ex}{0.5ex \@plus 0.1ex}{\normalsize\bf\raggedright}}
\renewcommand{\paragraph}{\@startsection{paragraph}{4}{\z@}{0.8ex \@plus 0.3ex \@minus 0.2ex}{-1em}{\normalsize\bf}}
\renewcommand{\normalsize}{\@setfontsize\normalsize\@xpt\@xipt
  \abovedisplayskip 5\p@ \@plus 2\p@ \@minus 3\p@
  \abovedisplayshortskip \z@ \@plus 2\p@
  \belowdisplayskip \abovedisplayskip
  \belowdisplayshortskip 3\p@ \@plus 2\p@ \@minus 2\p@}
\normalsize
\makeatother
\renewcommand{\paragraph}[1]{\vspace{.1em}\noindent\textbf{#1}}

\title{Few-shot Task Learning via Compositional Concept Inference}
\author{%
  Hanming Ye \quad\quad Yiding Song \quad\quad Yilun Du \\[3pt]
  Harvard University
}

\begin{document}

\maketitle
\vspace{-10pt}

\begin{abstract}
Humans can learn new tasks from just a few demonstrations. Prior methods like behavior cloning struggle to replicate this ability because they imitate demonstrations without learning the underlying concepts, such as goals, positional relations, and constraints. To address this challenge, we propose COIN, an approach that solves novel tasks by inferring familiar concepts from contextual demonstrations then composing them. We implement this approach with a diffusion model, and show that it is effective at few-shot learning across diverse domains. On tasks including object rearrangement and goal-oriented navigation, COIN recombines previously seen concepts to solve novel tasks at inference time. On the LIBERO robotics benchmark, COIN achieves a $96.6\%$ average success rate on LIBERO-90, matching pretrained policies such as $\pi_0$ with roughly $7\times$ fewer parameters. When fine-tuning on unseen tasks with limited demonstrations, COIN outperforms baselines by an increased margin, highlighting the advantage of concept inference over end-to-end policy adaptation in the few-shot regime. The website and code for this paper can be found at \url{https://compositional-concepts.github.io/}.
\end{abstract}

\section{Introduction}
\label{sec:intro}

Humans can learn a new task by observing a few demonstrations. We do not simply copy the demonstrated motions, but also infer the concepts behind them and recombine them in new situations. After watching someone shelve books by title, we can shelve a new set of books on a different shelf, even though no individual motion repeats. This ability to extract concepts from a few examples and compose these concepts in novel situations is a defining feature of human task learning. 

Replicating this ability in machine learning systems remains difficult, especially for sequential decision-making. A natural starting point is behavior cloning~\citep{pomerleau1989alvinn}, which trains a policy to imitate demonstrated actions directly. However, direct imitation does not by itself explain how to reuse the structure shared across tasks or how to recombine that structure when only a few demonstrations of a new task are available. Fine-tuning on those demonstrations can be brittle, since the policy needed for the new task may lie far from the policies encountered during training. Language conditioning offers a route for specifying task structure, and recent vision-language-action (VLA) models have shown that large pretrained representations can support broad robotic generalization~\citep{brohan2023rt1,zitkovich2023rt2,kim2024openvla,octo2024,black2024pi0}. However, language is not always a sufficient representation of a task. The same instruction can require different behaviors depending on object geometry or scene layout, and language descriptions often omit these procedural details. Moreover, recent works suggest that when conditions are difficult to distinguish, the training objective can collapse toward modeling the marginal action distribution, weakening the role of the language condition~\citep{dong2025conditioning}. 

\begin{figure}[t]
    \centering
    \includegraphics[width=\linewidth]{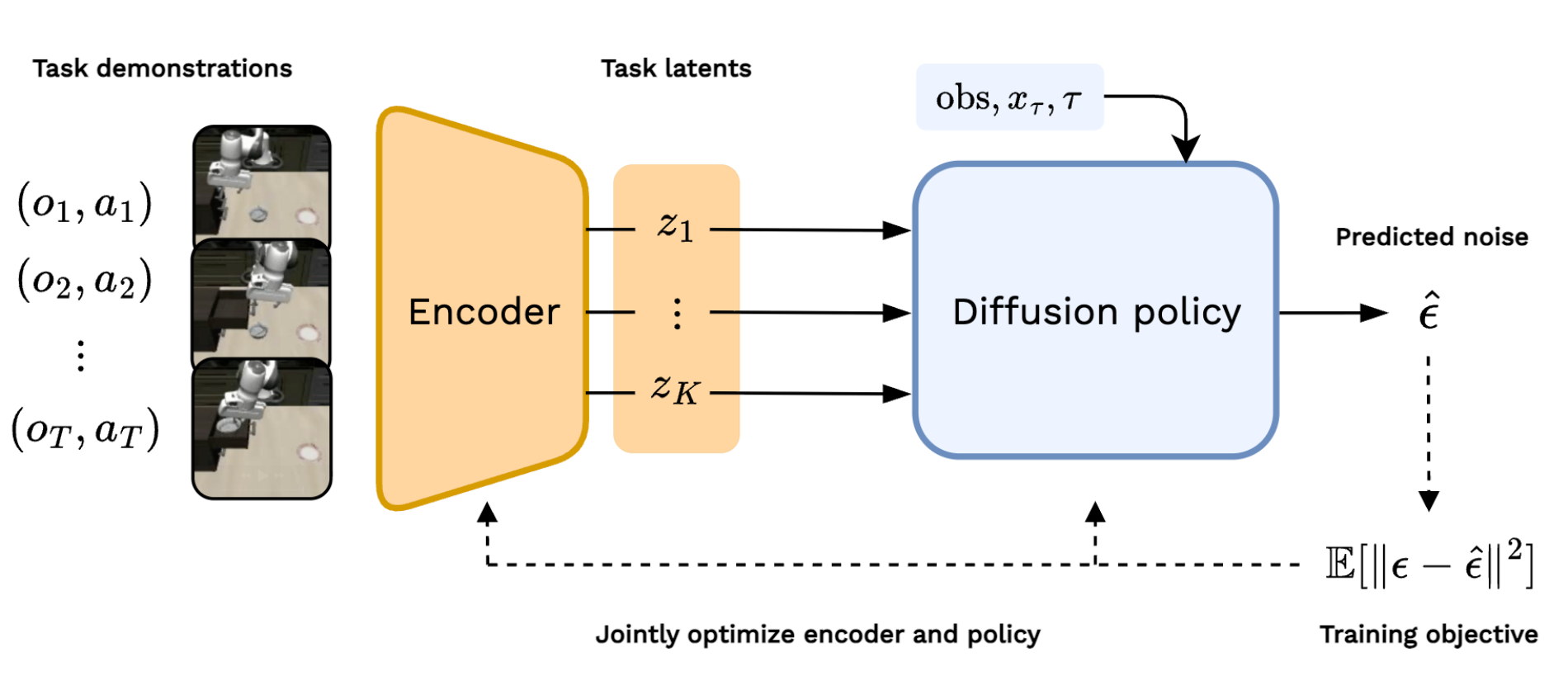}
    \vspace{-20pt}
    \caption{\textbf{COIN overview.} 
    We propose a method to learn tasks few-shot via ``compositional concept inference''. We infer concepts that describe a new task from contextual demonstrations, then compose these concepts into an action prediction. In practice, an encoder maps context demonstrations into $K$ latent concepts. A policy predicts one noise term per latent and sums them. The encoder and policy are trained jointly with a single denoising loss on a target trajectory sampled independently of the context demonstrations. Consequently, the encoder learns to represent the context as concepts that are useful for action generation. }
    \label{fig:main_method}
    \vspace{-10pt}
\end{figure}

In this work, we introduce COIN, a framework for few-shot imitation learning through compositional inference. COIN represents behavior in terms of \textit{task concepts}: reusable components of behavior such as spatial relations, motion styles, and constraints. Rather than specifying these concepts with labels or language, COIN infers them directly from demonstrations. We factor action generation into two components: an encoder that maps a demonstration into a set of latent concepts, and a policy conditioned on those concepts. During training on a diverse set of tasks, the encoder learns to extract behavioral structure shared across demonstrations, while the policy learns to enact the concepts it is given. A novel task is learned by inferring its concepts from a few contextual demonstrations, then generating actions conditioning on this composition of concepts. Figure~\ref{fig:main_method} gives an overview.

\begin{figure}
    \centering
    \includegraphics[width=1\linewidth]{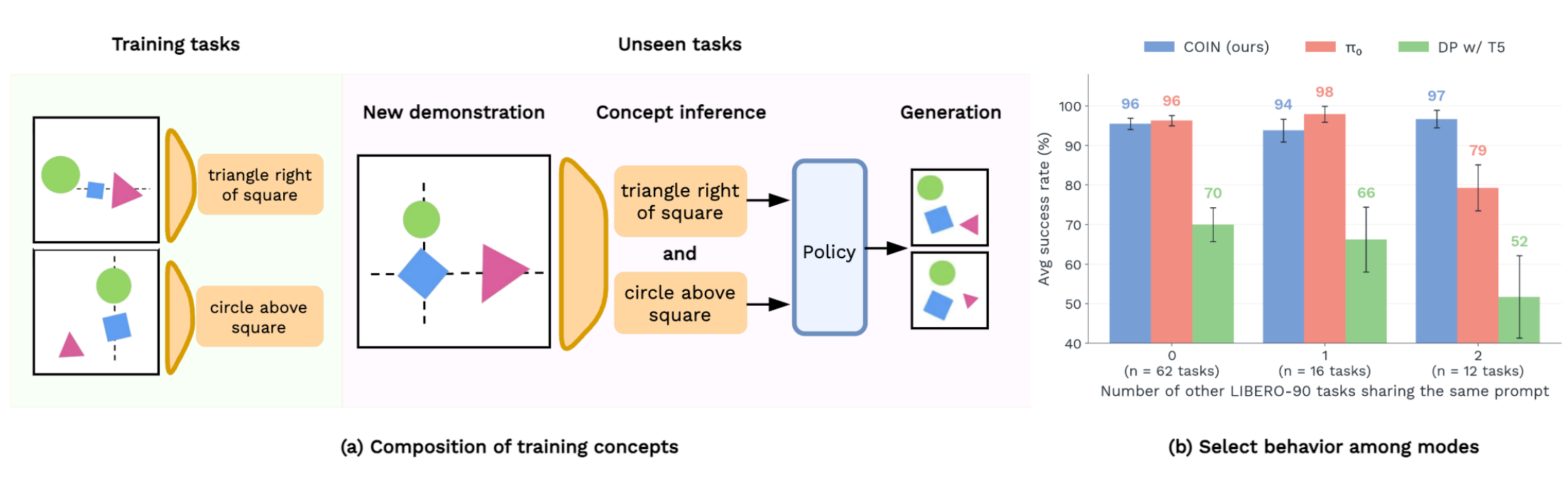}
    \vspace{-15pt}
    \caption{
\textbf{Mechanisms of COIN.}
\textbf{(a)} COIN infers reusable concepts from demonstrations and composes them to solve unseen tasks, such as combining separately learned spatial relations into a new object arrangement.
\textbf{(b)} Demonstration-inferred concepts help select the intended behavior when multiple tasks share similar or identical language prompts.}
    \label{fig:mechanisms}
    \vspace{-10pt}
\end{figure}

We study two mechanisms that make this approach effective for few-shot task learning, as illustrated in Figure~\ref{fig:mechanisms}. First, compositional concept inference allows the model to recombine concepts that appeared separately during training. For example, a model that has learned the relation ``inside'' and the attribute ``red'' can compose them to put the red object inside the box, even if it only saw these concepts in separate tasks. We evaluate this ability across object rearrangement and goal-oriented navigation, where COIN solves held-out concept compositions more reliably than non-compositional imitation baselines. Second, demonstration-inferred concepts offer a richer conditioning signal for action generation than language. For example, these concepts help the model select the intended behavior among multiple plausible modes, which is crucial when tasks share similar goals or language instructions but differ in scene geometry or object configuration.  In LIBERO, where many manipulation tasks have similar prompts but require different behaviors across scenes, COIN consistently outperforms strong baselines in few-shot experiments. Surprisingly, even when all data is made available, COIN achieves an average success rate of $96.6\%$ on LIBERO-90, matching VLAs like $\pi_0$ with roughly 7× fewer parameters. We further consolidate our claim by showing that conditioning on COIN’s task concepts is more effective than conditioning on alternatives like language or metric-learned embeddings. Together, compositional recombination and demonstration-conditioned mode selection allow COIN to learn new tasks more effectively from limited demonstrations.

Our contributions are summarized as follows: \textbf{(1) }We propose COIN, a framework for few-shot imitation learning that infers reusable concepts from task demonstrations and composes them to specify new behaviors.
\textbf{(2)} We evaluate COIN across object rearrangement and goal-oriented navigation, showing that concept composition enables stronger few-shot inference on held-out task compositions. We further evaluate COIN on LIBERO robotics tasks, showing that concepts inferred from demonstrations substantially improve few-shot fine-tuning over prior methods. \textbf{(3)} We analyze the mechanisms behind COIN's performance, providing evidence that compositional recombination and demonstration-conditioned mode selection help the policy learn new tasks from few demonstrations.

\section{Related Work}
\label{sec:related}

\paragraph{Few-shot imitation learning.}
Imitation learning traditionally trains policies to match demonstrated actions through behavior cloning~\citep{pomerleau1989alvinn}, or infers rewards from demonstrations through inverse reinforcement learning~\citep{ng2000algorithms,ziebart2008maximum,ho2016generative}. While effective with sufficient data, these approaches do not directly address how an agent should infer and reuse task structure from only a few examples. Meta-imitation and one-shot imitation methods instead train policies to adapt from a demonstration of a new task~\citep{duan2017one,finn2017one,zhou2020watch}. More recent in-context imitation approaches condition policies on demonstration trajectories at test time, treating demonstrations as prompts for action prediction~\citep{xu2022prompting,vosylius2025instant,zhang2024oneshot,dipalo2024keypoint}. TecNets~\citep{james2018task} instead compress demonstrations into a task embedding trained with a metric-learning loss. COIN differs from TecNets in two ways: its latents receive only the policy's denoising loss, and a demonstration maps to several latents whose noise predictions compose. These methods show that demonstrations can serve as rich task specifications. 

\paragraph{Inverse generative modeling.}
A close prior work is FTL-IGM~\citep{netanyahu2024ftligm}, which casts few-shot task learning as inverse generative modeling. It trains a generative model conditioned on language (T5) embeddings of the training concepts, and learns a new task by optimizing a latent so that the frozen model assigns high likelihood to the demonstrations. COIN differs in both halves: its task representation is learned from demonstrations through the policy's own loss rather than taken from a language model, and a new task is inferred by a forward pass rather than by test-time optimization. We measure the effects of both differences in Sections~\ref{sec:libero_full_data} and~\ref{sec:libero_fewshot}.

\paragraph{Generative and language-conditioned robot policies.}
Diffusion policies model multimodal action distributions by iterative denoising~\citep{ho2020denoising,janner2022planning,ajay2022conditional,chi2023diffusion}, and MoDE routes denoising through a mixture of experts~\citep{reuss2024mode}. Vision-language-action models such as RT-1, RT-2, OpenVLA, Octo, $\pi_0$, and $\pi_{0.5}$ condition on language and inherit web-scale vision-language pretraining~\citep{brohan2023rt1,zitkovich2023rt2,kim2024openvla,octo2024,black2024pi0,intelligence2025pi05}, and are adapted to new tasks by fine-tuning~\citep{kim2025finetuning}. Language is a compact and interpretable task specification, whereas demonstrations carry procedural detail at a higher collection cost~\citep{cohen2024survey}. COIN conditions on demonstrations and uses no language. 

\paragraph{Compositional generative models.}
Energy-based and diffusion models can represent concepts as separate energies or scores that are summed at inference time~\citep{du2021comet,liu2022composable,du2023reduce}, and Decomp Diffusion discovers such components without supervision~\citep{su2024decomp}. These methods infer components from the same image they reconstruct. COIN infers them from a different execution of the task and trains them through action generation. In robotics, composition has been used to combine diffusion policies, constraints, and guidance signals~\citep{janner2022planning,wang2024poco,wang2024itps}. COIN uses learned, composable concepts for few-shot imitation.

\section{Compositional Concept Inference}
\label{sec:method}

COIN learns new tasks by inferring latent task concepts from demonstrations and using those concepts to condition a diffusion policy. The method has two components: an encoder \(E_\phi\) that maps a demonstration into a set of concept latents, and a denoiser \(\epsilon_\theta\) that predicts actions conditioned on one concept latent at a time. We first formalize few-shot task learning and motivate representing tasks compositionally (Section~\ref{sec:method_setup}). Then, we find that turning this idea into a few-shot learner raises three challenges: the concepts of a new task are not labeled, inferring them invites a shortcut, and the inferred concepts must combine during generation. In turn, we address these in Sections~\ref{sec:method_infer} and~\ref{sec:method_compose}. Finally, Section~\ref{sec:method_new} describes how COIN learns and executes a new task.

\subsection{Few-shot task learning}
\label{sec:method_setup}

We assume a multi-task demonstration dataset. Each task \(m\) contains demonstrations $\mathcal{D}_m = \{\tau_m^i\}_{i=1}^{M_m}$, where each demonstration \(\tau = (o_{1:H}, a_{1:H})\) consists of observations and actions. Training covers a set of tasks $\mathcal{M}_{\mathrm{train}}$. At test time, a new task $m^\ast \notin \mathcal{M}_{\mathrm{train}}$ is specified by $k$ \emph{context demonstrations} $\mathcal{C} = \{\tau^1,\ldots,\tau^k\} \subset \mathcal{D}_{m^\ast}$, which are examples that indicate what behavior should be performed. The goal is a policy $\pi(a \mid o, \mathcal{C})$ that performs task $m^\ast$ from new initial states. 

Each task is composed of concepts such as attributes and relations. If each task is defined by a set of concepts $c_{1:K}$ drawn from a shared vocabulary, the number of possible tasks grows combinatorially with the vocabulary, while any training set covers only a small fraction of the combinations. A new task may therefore be globally unfamiliar (i.e., as measured in trajectory space), yet composed of locally familiar concepts. 

A natural way to state that a behavior must satisfy every concept of its task is a product of experts~\citep{du2021comet,liu2022composable}:
\begin{equation}
    p(x \mid c_{1:K}) \;\propto\; p(x)\prod_{k=1}^{K}\frac{p(x \mid c_k)}{p(x)},
    \label{eq:poe}
\end{equation}
under which a behavior \(x\) is likely only if it is likely under each concept. The score of this product is a sum of per-concept scores,
\begin{equation}
    \nabla_x \log p(x \mid c_{1:K}) \;=\; \sum_{k=1}^{K} \nabla_x \log p(x \mid c_k) \;-\; (K-1)\,\nabla_x \log p(x),
    \label{eq:score}
\end{equation}
and a diffusion model's noise prediction is a scaled score, \(\epsilon(x_t,t) = -\sqrt{1-\bar{\alpha}_t}\,\nabla_{x_t}\log p_t(x_t)\). Composing concepts therefore amounts to adding per-concept noise predictions~\citep{liu2022composable}. A model that has learned each term can generate a combination of concepts it has never seen together, because each term is evaluated on a concept it was trained on. Equation~\eqref{eq:score} motivates COIN's architecture (though it does not make the summed prediction an exact sampler for the product). 

\subsection{Inferring concepts from demonstrations}
\label{sec:method_infer}

Given that we want to model behavior as a composition of concepts, the subsequent challenge is that \textbf{concepts are not labeled}. Demonstrations do not come annotated with the concepts they instantiate, and for most tasks no vocabulary of concepts is given at all. Language provides a partial vocabulary, but the same instruction can require different behaviors in different scenes, and instructions omit procedural detail~\citep{dong2025conditioning}. Embeddings trained with an objective of their own, such as the metric-learning loss of TecNets~\citep{james2018task}, organize demonstrations by task identity, which is not necessarily what the policy needs in order to act.

To solve this, we use \textbf{amortized inference of concepts trained for control}. Given a context demonstration \(\tau\), COIN encodes it into \(K\) concept latents:
\begin{equation}
    E_\phi(\tau) = \{z_1,\ldots,z_K\}, \qquad z_k \in \mathbb{R}^{L}.
    \label{eq:encoder}
\end{equation}
The latents are learned end-to-end through the action-generation objective. We expect them to capture any reusable behavioral factor useful for control, such as goals, spatial relations, object configurations, or constraints. The encoder only receives the gradient of the policy's denoising loss as its training signal (Equation~\eqref{eq:loss}). At test time, the concepts of a new task are inferred in a single forward pass, rather than from optimizing a latent against a frozen generative model, \(z^\ast = \arg\min_z \mathcal{L}(z)\), as in inverse generative modeling~\citep{netanyahu2024ftligm}.

In practice, we use an MLP as the encoder. For low-dimensional domains, the MLP operates on pooled trajectory features. For image-based manipulation, demonstration frames are first embedded with the same observation encoder used by the policy, and the resulting features are mapped to concept latents.

Another challenge is that \textbf{the encoder can take a shortcut} by lowering the action-prediction loss without learning the task: if it sees the trajectory the policy must denoise, it can simply describe that trajectory. However, we want the latents to encode concepts that represent the overall behavior for the task, not any particular trajectory. To solve this, during training, we randomly sample a task then sample the context demonstration and the target trajectory independently from that task:
\begin{equation}
    m \sim p(m), \qquad \tau_c \sim \mathcal{D}_m, \qquad \tau \sim \mathcal{D}_m .
    \label{eq:sampling}
\end{equation}
Thus, \textit{the encoder is trained to infer information from one rollout that helps predict actions in another rollout of the same task.} As the ablations in Table~\ref{tab:components} show, this improves success substantially. 

\subsection{Composing concepts in the denoiser}
\label{sec:method_compose}

After inferring concepts from demonstrations, we need to compose these concepts during generation. If we use a single conditioning vector (e.g., the average of the concept latents), then this vector could be outside the training distribution seen by the policy. COIN instead keeps the concepts separate until generation and combines them in the noise prediction. 

\paragraph{Additive composition.} COIN uses a diffusion policy to model the action distribution~\citep{ho2020denoising,chi2023diffusion}. Let \(x_0\) denote the target action, action chunk, or trajectory segment. We sample a diffusion step \(t\) and noise \(\epsilon \sim \mathcal{N}(0,I)\), and form
\(
    x_t = \sqrt{\bar{\alpha}_t}x_0 + \sqrt{1-\bar{\alpha}_t}\epsilon .
\)
A denoising network \(\epsilon_\theta(x_t,t,o,z_k)\) predicts the added noise from the noisy action variable, diffusion step, current observation, and one concept latent. The key operation is composition across concept latents. For a demonstration encoded as \(\{z_1,\ldots,z_K\}\), COIN predicts
\begin{equation}
    \hat{\epsilon}_\theta(x_t,t,o,\tau_c)
    =
    \sum_{k=1}^{K}
    \epsilon_\theta(x_t,t,o,z_k).
    \label{eq:compose}
\end{equation}
The encoder and policy are trained jointly with the composed denoising loss, and with nothing else:
\begin{equation}
    \mathcal{L}_{\mathrm{COIN}}(\theta,\phi)
    =
    \mathbb{E}_{m,\,\tau_c,\,\tau,\,t,\,\epsilon}
    \left[
        \left\|
            \epsilon -
            \sum_{k=1}^{K}
            \epsilon_\theta(x_t,t,o,z_k)
        \right\|_2^2
    \right],
    \qquad
    \{z_k\}_{k=1}^{K}=E_\phi(\tau_c),
    \label{eq:loss}
\end{equation}
where \(m\), \(\tau_c\), and \(\tau\) follow Equation~\eqref{eq:sampling}, and the observation \(o\) and target \(x_0\) come from \(\tau\) (Algorithm~\ref{alg:train}).
Here, each latent contributes an additive denoising direction, and the policy learns how these directions combine to explain the target behavior. This design is motivated by score-based composition in diffusion models~\citep{liu2022composable,wang2024poco}, but the concept latents and denoiser are trained jointly for imitation learning. 

When multiple context demonstrations are provided, COIN encodes them independently and concatenates their concept latents. The denoiser then receives each latent through the same shared composition rule. Because the rule is the same for every latent, latents can also be pooled across demonstrations of different concepts (Section~\ref{sec:num_concepts_results}). 

\begin{figure}[t]
\centering
\begin{minipage}[t]{0.48\linewidth}
\begin{algorithm}[H]
\caption{Training COIN}
\label{alg:train}
\small
\begin{algorithmic}[1]
\Require datasets $\{\mathcal{D}_m\}$; $E_\phi$, $\epsilon_\theta$
\Repeat
  \State $m \sim p(m)$ \Comment{sample a task}
  \State $\tau_c \sim \mathcal{D}_m$, \ $\tau \sim \mathcal{D}_m$ \Comment{independently}
  \State $\{z_1,\ldots,z_K\} \gets E_\phi(\tau_c)$ \Comment{infer concepts}
  \State $(o, x_0) \gets$ observation and actions from $\tau$
  \State $t \sim \mathcal{U}\{1,\ldots,T\}$, \ $\epsilon \sim \mathcal{N}(0, I)$
  \State $x_t \gets \sqrt{\bar\alpha_t}\,x_0 + \sqrt{1-\bar\alpha_t}\,\epsilon$
  \State $\hat\epsilon \gets \sum_{k} \epsilon_\theta(x_t, t, o, z_k)$ \Comment{compose}
  \State update $\theta, \phi$ by $\nabla_{\theta,\phi}\,\|\epsilon - \hat\epsilon\|_2^2$
\Until{converged}
\end{algorithmic}
\end{algorithm}
\end{minipage}\hfill
\begin{minipage}[t]{0.48\linewidth}
\begin{algorithm}[H]
\caption{Learning and executing a new task}
\label{alg:new}
\small
\begin{algorithmic}[1]
\Require demonstrations $\mathcal{C}$; trained $E_\phi$, $\epsilon_\theta$
\If{fine-tuning}
  \State run Algorithm~\ref{alg:train} on $\mathcal{C}$
\EndIf
\State $Z \gets \bigcup_{i=1}^{k} E_\phi(\tau^i)$ \Comment{infer concepts once}
\While{task not done}
  \State observe $o$; \ $x_T \sim \mathcal{N}(0, I)$
  \For{$t = T, \ldots, 1$}
    \State $\hat\epsilon \gets \sum_{z \in Z} \epsilon_\theta(x_t, t, o, z)$ \Comment{compose}
    \State $x_{t-1} \gets \textsc{SamplerStep}(x_t, \hat\epsilon, t)$
  \EndFor
  \State execute the first actions of $x_0$
\EndWhile
\end{algorithmic}
\end{algorithm}
\end{minipage}
\end{figure}

\subsection{Learning and executing a new task}
\label{sec:method_new}

To learn a new task, COIN encodes its context demonstrations once, \(Z = \bigcup_{i} E_\phi(\tau^i)\), and holds the resulting concept latents fixed while sampling actions with the composed prediction of Equation~\eqref{eq:compose} (Algorithm~\ref{alg:new}). In the concept-learning domains (Section~\ref{sec:few_shot_inference}) this is all COIN does and no weights are updated. On held-out LIBERO tasks (Section~\ref{sec:libero_fewshot}), we additionally fine-tune encoder and policy on the same $k$ demonstrations with \(\mathcal{L}_{\mathrm{COIN}}\), and at evaluation the encoder sees only those $k$ demonstrations.

COIN wraps around any conditional diffusion or flow-matching model, so the same concept-composition rule can be used with different action-generation architectures. Object rearrangement uses an MLP denoiser for single-step prediction. Goal navigation uses a temporal U-Net over trajectory segments. In these models, the diffusion timestep, current conditioning observation, and concept latent are concatenated into a conditioning vector that is injected into the denoising network. For LIBERO, we use an image-based transformer diffusion policy over action chunks~\citep{chi2023diffusion}. 

\section{Composing Concepts to Learn New Tasks}
\label{sec:few_shot_inference}

We first test whether COIN learns new tasks by inference alone, in two domains adapted from \citet{netanyahu2024ftligm}: object rearrangement and goal-oriented navigation. Evaluation covers training concepts, compositions of training concepts that training never showed together, and, in object rearrangement, novel concepts not seen in training. The model receives five demonstrations of a held-out task, infers its concept latents, and generates behavior without any weight update.

\paragraph{Baselines.} \textbf{FTL-IGM} optimizes latent variables under a frozen conditional diffusion model~\citep{netanyahu2024ftligm}. \textbf{BC} is a goal-conditioned behavior-cloning policy whose conditioning input is optimized from the demonstrations. \textbf{VAE} learns a reconstructive latent space and optimizes a latent for each new task. In navigation we also compare to an \textbf{in-context} policy that conditions directly on demonstration trajectories.

\begin{figure}[t]
    \centering
    \includegraphics[width=\linewidth]{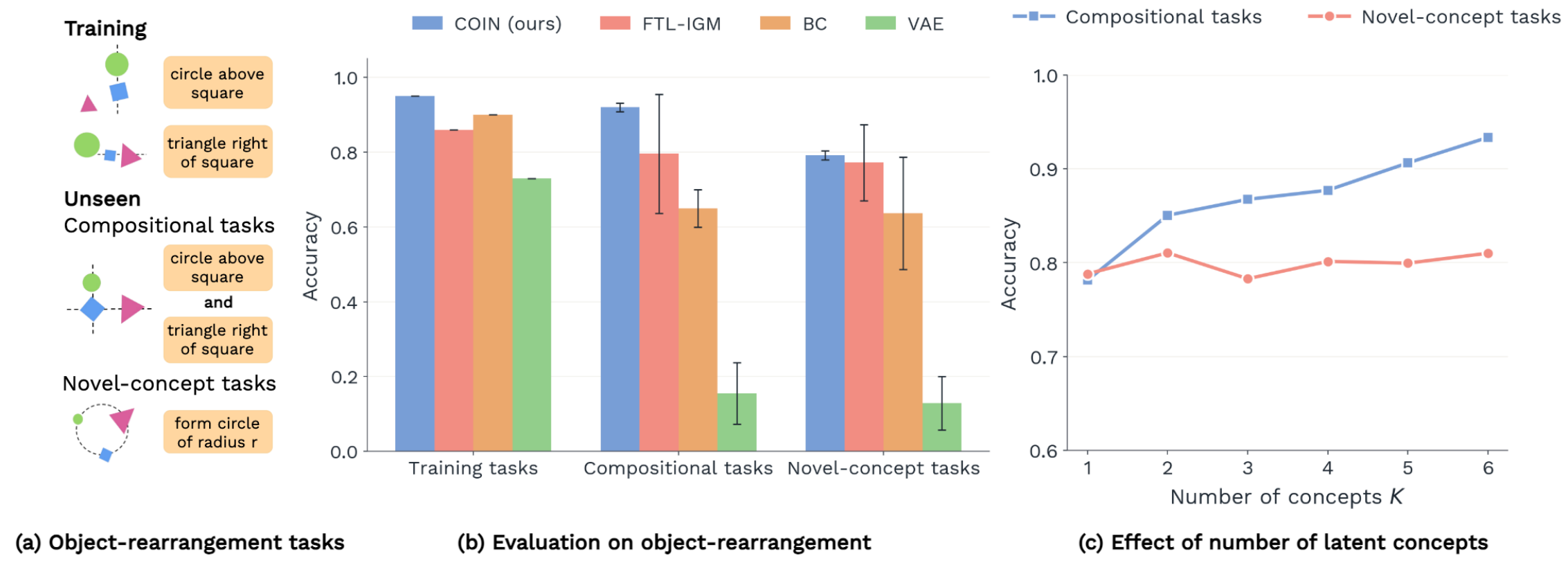}
    \vspace{-10pt}
    \caption{\textbf{Object rearrangement.}     \textbf{(a)} Training tasks contain a single spatial relation between two objects, while held-out compositional tasks require satisfying multiple training relations simultaneously and novel-concept tasks require relations not explicitly seen during training.
    \textbf{(b)} COIN outperforms baselines on all categories of tasks. 
    \textbf{(c)} Increasing the number of concept latents $K$ improves accuracy on compositions of training concepts but has little effect on novel-concept tasks.}
    \label{fig:object_rearrangement}
    \vspace{-5pt}
\end{figure}

\subsection{Object rearrangement: composing spatial relations}
\label{sec:object_rearrangement_results}

The object-rearrangement domain tests whether a model can infer relational concepts from demonstrations and combine them into new constraints. Each scene contains three geometric objects with continuous positions. Training concepts specify a single pairwise relation, such as placing one object above or to the right of another. At evaluation, the model must either reproduce training relations, compose two training relations in a new conjunction, or infer a novel relation such as a diagonal or circular arrangement.

Figure~\ref{fig:object_rearrangement} shows that COIN performs strongly across all three settings. This directly tests compositionality, as the model must satisfy multiple relational constraints simultaneously, even though each constraint was learned separately. BC and VAE degrade substantially in the compositional regime, suggesting that direct conditioning and reconstructive latents do not reliably capture reusable relational structure. FTL-IGM remains competitive, but COIN achieves stronger compositional performance while using amortized concept inference rather than test-time latent optimization. The strong performance of COIN, particularly on compositional tasks, suggests that the concept inference approach indeed combines separately learned relational factors into a coherent generation.

\subsection{Effect of the number of concept slots}
\label{sec:num_concepts_results}

We next vary the number of latent concepts \(K\) to test whether COIN's gains are tied to its compositional representation. Figure~\ref{fig:object_rearrangement}c shows a clear separation between two regimes. Accuracy on compositions of training concepts improves steadily as \(K\) increases, while performance on novel-concept tasks remains comparatively flat.

This pattern suggests that more latent concepts help represent and recombine structure already covered by the training concept family, but do not by themselves solve extrapolation to concepts outside that family. In other words, increasing $K$ improves the resolution of the learned compositional space, but does not necessarily expand its support. This pattern supports the interpretation that COIN's main advantage in the previous experiments comes from compositional recombination, while novel concepts remain limited by the distance between the new concept and the training distribution.

To test how the concepts are combined, we give the model demonstrations of each of the two relations separately and keep the trained model fixed. Averaging the two latents and generating with the result succeeds in $0.33$ of cases. Generating with both latents, by averaging their two noise predictions at each step, succeeds in $0.70$ (Appendix~\ref{app:e1-three-level}). Combining concepts through their noise predictions, as COIN does, therefore learns tasks better than combining their latents.

\begin{figure}[t]
    \centering
    \includegraphics[width=0.85\linewidth]{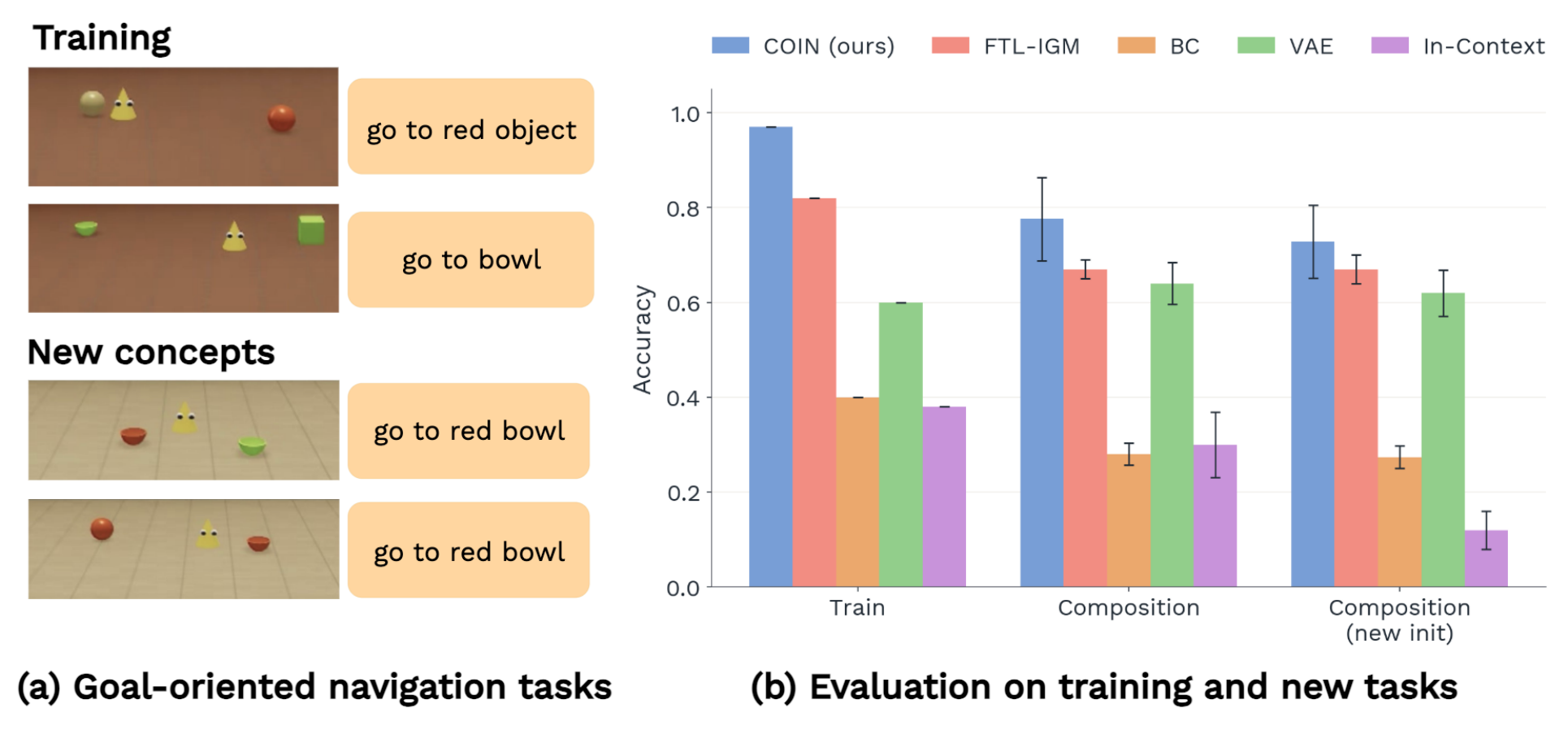}
    \caption{\textbf{Goal-oriented navigation.} \textbf{(a)} Training tasks specify a single attribute, while held-out tasks require two attributes, such as navigating to the red bowl, and distractors share one attribute with the target.
    \textbf{(b)} COIN achieves the highest accuracy on training tasks, held-out compositions, and compositions evaluated from new initial states.}
    \label{fig:goal_navigation}
    \vspace{-5pt}
\end{figure}

\subsection{Goal-oriented navigation}
\label{sec:goal_navigation_results}

The goal-navigation domain tests whether concept inference can identify the intended target under distractors. An agent must navigate to one of two objects, each defined by color and shape. Training tasks specify a single target attribute, such as ``go to the red object'' or ``go to the bowl.'' At test time, tasks require a novel binding of two attributes, such as ``go to the red bowl.'' Distractors share one attribute with the target, so success requires binding color and shape rather than following either attribute alone.

Figure~\ref{fig:goal_navigation} shows that COIN outperforms all baselines on training tasks, held-out attribute compositions, and compositions evaluated from new initial states. The new-initial-state setting is especially diagnostic because the model cannot succeed by reproducing the geometry of the demonstrations. It must infer which object is the target and navigate to it from a different starting configuration. COIN's performance in this setting suggests that the inferred concepts encode task intent, such as the target attribute binding, rather than only trajectory-level correlations.

\section{Few-Shot Learning on LIBERO Manipulation Tasks}
\label{sec:libero_results}

We next evaluate COIN on robot manipulation in LIBERO~\citep{liu2023libero}. These experiments ask three questions: whether demonstration-inferred concepts scale to high-dimensional control, whether they improve few-shot adaptation to manipulation tasks, and which parts of the model are responsible for this improvement.

We consider two evaluation settings. First, we train and evaluate on LIBERO-90. Second, following prior few-shot manipulation work~\citep{zheng2024prise,gupta2025deps}, we  pretrain each model on 80 tasks from LIBERO-90 and fine-tune on the remaining 10 tasks with a limited number of demonstrations per task (Appendix~\ref{app:libero-fewshot}). We report average success rate over $20$ rollouts per task unless stated otherwise.

\paragraph{Baselines.} To isolate the task representation, most baselines share COIN's policy exactly (a $24$-layer transformer denoiser with ResNet visual encoders, the same data processing and training recipe) and differ only in the conditioning module. \textbf{Task label} conditions on a one-hot task identity. \textbf{Language} conditions on a T5-base embedding of the instruction, frozen or fine-tuned, placed where COIN's task latent goes. \textbf{TecNets-style} trains COIN's encoder with the TecNets recipe~\citep{james2018task}: an L2-normalized embedding with a hinge-margin metric loss, averaged over demonstrations. \textbf{Variational} adds a KL penalty ($10^{-4}$) on a Gaussian encoder to the denoising loss and uses the mean at evaluation. \textbf{In-context} has no encoder: the policy's observation encoder embeds the demonstration frames, which the denoiser attends to as context tokens. \textbf{Test-time optimization} follows FTL-IGM's mechanism: it optimizes a task latent against the frozen pretrained policy. Apart from the trainable T5 encoder, every baseline is within $3\%$ of COIN's parameter count (Appendix~\ref{app:baseline-arch}). We also fine-tune $\pi_0$~\citep{black2024pi0} ourselves with its official recipe and evaluate it under our protocol.

On LIBERO, we find that COIN with a single pooled latent ($K{=}1$) performs on par with additive composition of $K{=}2$ latents at matched capacity ($95.1$ vs.\ $94.4$ on LIBERO-90). We hypothesize that this is because LIBERO data and tasks are not sufficiently compositional. Most LIBERO-90 tasks have a single goal ($79$ of $90$ have one goal condition with no additional constraint; see Appendix~\ref{app:k-ablation}). Consequently, without pretraining on additional data, extra concept latents likely bring no gain. We therefore use $K{=}1$ for all LIBERO results. 

\newsavebox{\tbla}
\newsavebox{\tblb}
\newsavebox{\tblc}

\begin{table}[t]
\centering
\sbox{\tbla}{%
  \footnotesize
  \setlength{\tabcolsep}{2pt}%
  \renewcommand{\arraystretch}{1.285714}%
  \begin{tabular}[b]{@{}lc@{}}
    \toprule
    Method & LIBERO-90 \\
    \midrule
    Diffusion Policy & $64.5$ \\
    BAKU~\citep{haldar2024baku} & $90.0$ \\
    MoDE~\citep{reuss2024mode} & $91.0$ \\
    $\pi_0$~\citep{black2024pi0} & $92.3$ \\
    FLOWER~\citep{reuss2025flower} & $94.7$ \\
    \textbf{COIN} & $\mathbf{96.6 \pm 0.2}$ \\
    \bottomrule
  \end{tabular}%
}%
\begin{minipage}[t]{\wd\tbla}
  \usebox{\tbla}\par\vspace{4pt}
  \captionof{table}{\textbf{LIBERO-90} comparison.}
  \label{tab:libero_main}
\end{minipage}\hfill
\sbox{\tblb}{%
  \footnotesize
  \setlength{\tabcolsep}{2pt}%
  \renewcommand{\arraystretch}{1}%
  \begin{tabular}[b]{@{}lc@{}}
    \toprule
    Variant & Success \\
    \midrule
    Conditioning: task label & $66.2$ \\
    Conditioning: frozen T5 & $64.5$ \\
    Conditioning: trainable T5 & $84.3$ \\
    Context: fixed pair & $80.7$ \\
    Context: target trajectory & $63.5$ \\
    Encoder loss: TecNets & $86.4$ \\
    Encoder loss: variational & $85.0$ \\
    \textbf{COIN} & $\mathbf{95.1}$ \\
    \bottomrule
  \end{tabular}%
}%
\begin{minipage}[t]{\wd\tblb}
  \usebox{\tblb}\par\vspace{4pt}
  \captionof{table}{\textbf{Changing one component} of COIN.}
  \label{tab:components}
\end{minipage}\hfill
\sbox{\tblc}{%
  \footnotesize
  \setlength{\tabcolsep}{2pt}%
  \renewcommand{\arraystretch}{1.285714}%
  \begin{tabular}[b]{@{}lcc@{}}
    \toprule
    Method & 1 demo & 5 demos \\
    \midrule
    Language (trainable T5) & $39.8$ & $67.2 \pm 0.4$ \\
    In-context & $38.5$ & $70.5$ \\
    $\pi_0$ & $36.5$ & $59.5$ \\
    TecNets & $33.6 \pm 0.4$ & $64.3$ \\
    Task label & $25.3$ & $65.5 \pm 1.4$ \\
    \textbf{COIN} & $\mathbf{52.3 \pm 4.4}$ & $\mathbf{77.5 \pm 0.3}$ \\
    \bottomrule
  \end{tabular}%
}%
\begin{minipage}[t]{\wd\tblc}
  \usebox{\tblc}\par\vspace{4pt}
  \captionof{table}{\textbf{Few-shot learning} of held-out tasks.}
  \label{tab:fewshot}
\end{minipage}
\vspace{-10pt}
\end{table}

\subsection{Evaluation on LIBERO-90}
\label{sec:libero_full_data}

COIN outperforms the published results in Table~\ref{tab:libero_main} (Table~\ref{tab:l90-published} lists all published LIBERO-90 results), and on the same $80$ tasks it ties $\pi_0$, which we fine-tune with its official recipe and evaluate under our protocol. This result is notable because COIN does not rely on language instructions, web-scale vision-language pretraining, or a large VLA backbone. Task information enters only through latents inferred from demonstrations. COIN ties $\pi_0$ with roughly $7\times$ fewer parameters ($0.47$B vs.\ $3.3$B), suggesting that concept inference from demonstrations can be an efficient alternative to scaling language-based backbones.

We examine why COIN is effective at robot manipulation, and find that three components are necessary: conditioning on demonstrations, sampling the context demonstration independently of the target trajectory, and training the encoder through the policy's own loss. Removing or replacing any one of them at matched architecture and data lowers success (Table~\ref{tab:components}). This empirically illustrates how COIN's differences from previous methods enable its generalization. Beyond direct latent inference from demonstrations, COIN also trains task representations for control, through the policy's own loss. The TecNets-style and variational encoders are explicit task embeddings as well, so the gain comes from the training signal rather than from having an embedding at all. 

\subsection{Few-shot fine-tuning on held-out tasks}
\label{sec:libero_fewshot}

\begin{figure}[t]
\centering
\scriptsize
\begin{minipage}[t]{0.285\linewidth}
\centering
\includegraphics[height=3.4cm]{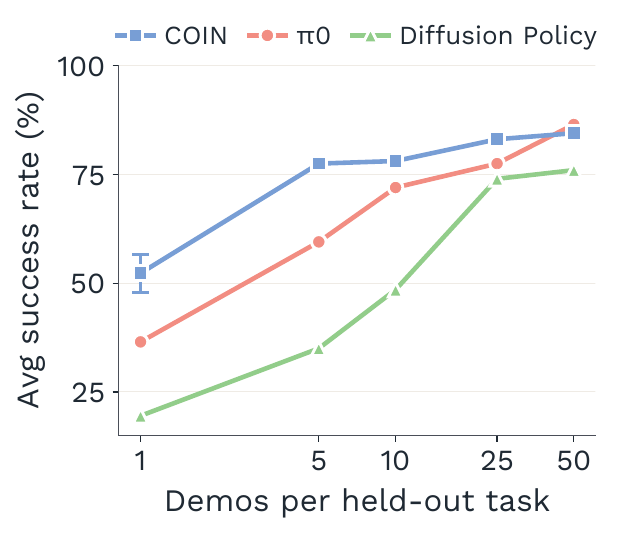}\\[2pt]
\textbf{(a)} Few-shot fine-tuning
\end{minipage}\hfill
\begin{minipage}[t]{0.345\linewidth}
\centering
\includegraphics[height=3.4cm]{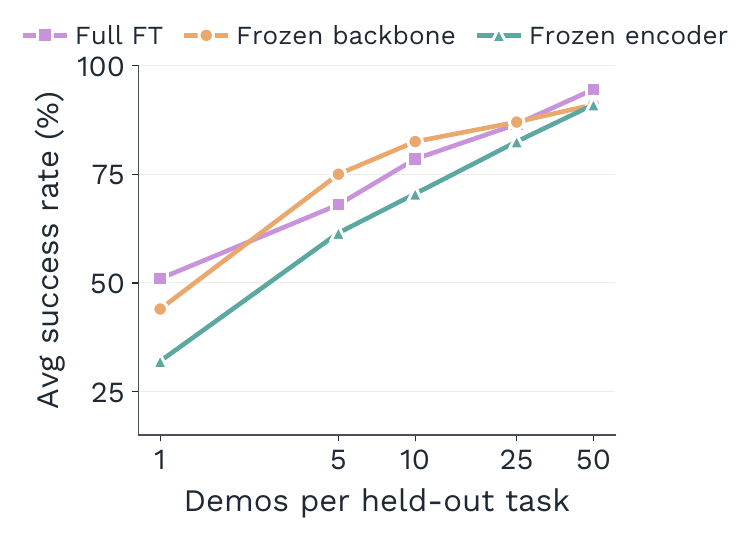}\\[2pt]
\textbf{(b)} Freezing parts of COIN
\end{minipage}\hfill
\begin{minipage}[t]{0.365\linewidth}
\centering
\includegraphics[height=3.4cm, trim=5 10 443 17, clip]{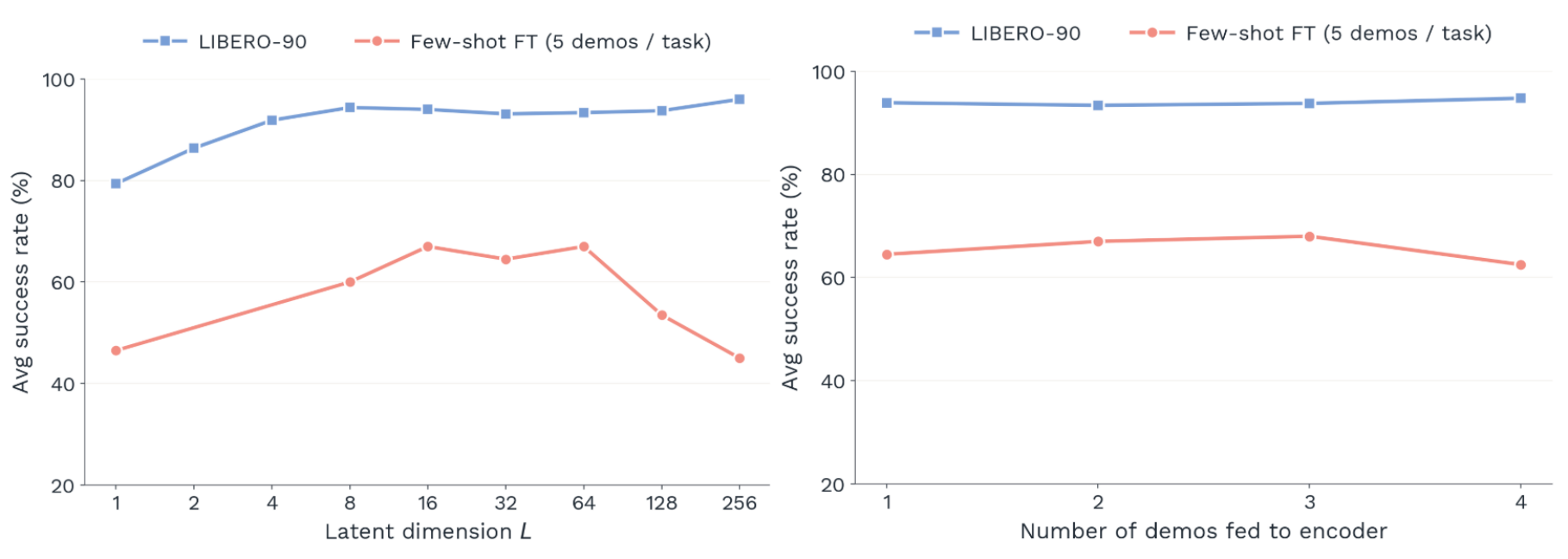}\\[2pt]
\textbf{(c)} Concept latent dimension
\end{minipage}
\vspace{5pt}
\caption{\textbf{Few-shot fine-tuning and latent dimension on LIBERO.} \textbf{(a)} Models are pretrained on LIBERO-80 and fine-tuned on held-out tasks with a limited number of demonstrations per task. COIN outperforms Diffusion Policy at every budget and $\pi_0$ up to $25$ demonstrations, with the relative improvement increasing as data becomes more limited.
    \textbf{(b)} Freezing parts of COIN during fine-tuning. Freezing the denoising backbone performs similarly to full fine-tuning, while freezing the demonstration encoder hurts performance in low-data regimes.  \textbf{(c)} Intermediate latent sizes perform best and very small latents underfit, while very large latents hurt few-shot adaptation.}
\label{fig:libero_fewshot}
\vspace{-10pt}
\end{figure}

We next evaluate adaptation to held-out LIBERO tasks. Models are pretrained on LIBERO-80 and fine-tuned on the held-out 10 tasks with $1$, $5$, $10$, $25$, or $50$ demonstrations per task. Figure~\ref{fig:libero_fewshot}a shows that COIN outperforms Diffusion Policy at every data budget and $\pi_0$ at every budget up to $25$ demonstrations. The advantage is largest when demonstrations are scarce: with only one demonstration per held-out task, COIN reaches roughly $52\%$ average success, compared to roughly $37\%$ for $\pi_0$ and $20\%$ for Diffusion Policy. 

As the number of demonstrations increases, all methods improve, and COIN keeps its advantage up to $25$ demonstrations. This suggests that COIN is not only learning a stronger in-distribution manipulation policy, but also a representation that transfers more efficiently to new tasks. Rather than adapting from only a language instruction or a monolithic policy state, COIN adapts through a demonstration encoder trained to map examples into behaviorally useful concept latents. 

One explanation is that COIN forms more expressive task latents. When several tasks share an instruction, language cannot say which one is meant, but a demonstration can. We group LIBERO-90 tasks by the number of other tasks that share the exact same language prompt. Figure~\ref{fig:mechanisms}b shows that COIN remains stable as prompt sharing increases. On tasks with no shared prompt, COIN and $\pi_0$ both achieve $96\%$ success. When two other tasks share the same prompt, however, $\pi_0$ drops to $79\%$, and a language-conditioned Diffusion Policy baseline drops to $52\%$. COIN remains at $97\%$. This trend is consistent with the argument that when language is less discriminative, demonstrations provide additional procedural evidence about which behavior is intended. Moreover, Appendix~\ref{app:prompt-ambiguity} and Figure~\ref{fig:app_rescue_vs_textsim} show that the improvement of COIN over a language-conditioned baseline is correlated with the similarity of a task's text prompt to its nearest neighboring prompts. Together, these results suggest that demonstration-inferred concepts help the policy select among visually and linguistically similar manipulation behaviors.

\paragraph{Comparison across few-shot adaptation paradigms.} In Table~\ref{tab:fewshot}, we also compare COIN with different ways a policy can be informed about a new task: a task label, a language instruction, a meta-imitation embedding of the demonstrations (TecNets-style), the demonstrations themselves as context (in-context), and a large pretrained VLA ($\pi_0$). Every method except $\pi_0$ shares COIN's architecture, and all are fine-tuned on the same number of demonstrations. COIN outperforms every alternative at both budgets. Methods trained to use demonstrations do not automatically adapt well: the in-context policy, which attends to the raw demonstration frames, trails COIN, and the TecNets-style embedding, trained with its own metric objective, adapts worse than language. Inferring the task without fine-tuning is not enough either: optimizing a task latent against the frozen policy, as FTL-IGM does, recovers less than half of what fine-tuning achieves and adds little on top of it (Appendix~\ref{app:tto}). Retrieving related data from the pretraining set, as STRAP~\citep{memmel2025strap} does, complements demonstration conditioning but does not replace it (Appendix~\ref{app:strap}). Together, these comparisons indicate that COIN's few-shot advantage comes from a task representation trained for control.

\subsection{Improvements Come from Adapting the Demonstration Encoder}
\label{sec:libero_encoder_adaptation}

To understand what changes during few-shot fine-tuning, we compare full fine-tuning to variants that freeze different parts of COIN. Figure~\ref{fig:libero_fewshot}b shows that freezing the denoising backbone performs similarly to full fine-tuning across data budgets. In contrast, freezing the demonstration encoder hurts performance, especially in the low-data regime. Figure~\ref{fig:app_drift} corroborates this by showing that the denoiser undergoes substantially lighter updates during fine-tuning. 

This pattern suggests that pretraining COIN on many concept-action pairs gives the denoiser a robust prior over how different task concepts should be enacted. Few-shot adaptation does not need to relearn the entire action-generation model. This highlights that the action prior largely transfers, while the demonstration-to-concept mapping is what must align to new tasks.

\subsection{Robustness to Distribution Shift}
\label{sec:libero_plus}

We next test whether conditioning on demonstrations makes COIN fragile under distribution shift. LIBERO-Plus~\citep{fei2025liberoplus} perturbs LIBERO's tasks. On this evaluation suite, we apply its robot initial-pose perturbations to $20$ LIBERO-90 tasks and evaluate three policies that differ only in their conditioning: demonstrations (COIN), language (trainable T5), and a task label (Table~\ref{tab:libero_plus} in Appendix~\ref{app:libero-plus}). All three lose a similar amount of success, so COIN keeps its advantage from demonstration conditioning: demonstrations are not the fragile part under this shift.

\subsection{Latent Size and Number of Demonstrations}
\label{sec:libero_sweeps}

Figure~\ref{fig:libero_fewshot}c varies the concept latent dimension, and Figure~\ref{fig:app_n_sweep} in Appendix~\ref{app:latent-sweeps} the number of demonstrations fed to the encoder. Very small concept latents bottleneck performance, while overly large latents can hurt few-shot fine-tuning, likely because they make it easier to overfit the limited demonstrations. Increasing the number of demonstrations fed to the encoder has a relatively small effect, consistent with our main observation that most of the gain comes from the learned demonstration-conditioning interface rather than averaging many context demonstrations.

\section{Discussion and Limitations}
\label{sec:discussion}

COIN shows that demonstrations can serve as more than action supervision: they can provide a task-conditioning signal for inferring reusable behavioral structure. Across controlled domains, COIN is strongest when new tasks require recombining concepts seen during training. On LIBERO, the same mechanism scales to image-based manipulation, improving few-shot fine-tuning and achieving strong full-data performance without language conditioning.

\paragraph{Limitations.} First, the learned concept latents are not guaranteed to be human-interpretable, even when the model behaves compositionally. Second, COIN is better at recombining concepts within the training distribution than extrapolating to entirely new concepts, as suggested by the weaker gains on novel-concept tasks. Third, compositional denoising requires one denoiser call per concept latent, increasing inference cost when many concepts are used. Fourth, demonstrations are costlier to collect than an instruction and specific to an embodiment, and a wrong demonstration yields coherent execution of the wrong task. Fifth, one-demonstration results depend on which demonstration is drawn. Finally, we evaluate only in simulation.

Future work should probe the learned concept space more directly, improve the efficiency of compositional denoising, and test whether demonstration-inferred concepts transfer to real robots and longer-horizon task compositions.

\section*{Acknowledgments and Disclosure of Funding}
The authors thank their mentor, Yilun Du, for his insightful ideas and continued advice. Additionally, we are grateful to our families for their support during the research process, and to our roommates in Quincy around whom we conducted the work leading to this paper. Lastly, the authors thank Chenguang Li, Jorin Overwiening, Haim Sompolinsky, Krishiv Singhal, Aditya Agrawal, and Abhay Malik for their inspiration over the course of the authors' research journeys. Parts of this work were completed while the authors were interns at Waddle Labs, which provided the authors with compute via 8x A100s. This work has been made possible in part by a gift from the Chan Zuckerberg Initiative Foundation to establish the Kempner Institute for the Study of Natural and Artificial Intelligence at Harvard University.

{
\small
\bibliographystyle{plainnat}
\bibliography{cr_references}

\begin{thebibliography}{44}
\providecommand{\natexlab}[1]{#1}
\providecommand{\url}[1]{\texttt{#1}}
\expandafter\ifx\csname urlstyle\endcsname\relax
  \providecommand{\doi}[1]{doi: #1}\else
  \providecommand{\doi}{doi: \begingroup \urlstyle{rm}\Url}\fi

\bibitem[Ajay et~al.(2023)Ajay, Du, Gupta, Tenenbaum, Jaakkola, and
  Agrawal]{ajay2022conditional}
Anurag Ajay, Yilun Du, Abhi Gupta, Joshua~B. Tenenbaum, Tommi~S. Jaakkola, and
  Pulkit Agrawal.
\newblock Is conditional generative modeling all you need for decision-making?
\newblock In \emph{International Conference on Learning Representations}, 2023.
\newblock URL \url{https://openreview.net/forum?id=sP1fo2K9DFG}.

\bibitem[Black et~al.(2024)Black, Brown, Driess, Esmail, Equi, Finn, Fusai,
  Groom, Hausman, Ichter, Jakubczak, Jones, Ke, Levine, Li-Bell, Mothukuri,
  Nair, Pertsch, Shi, Tanner, Vuong, Walling, Wang, and
  Zhilinsky]{black2024pi0}
Kevin Black, Noah Brown, Danny Driess, Adnan Esmail, Michael Equi, Chelsea
  Finn, Niccolo Fusai, Lachy Groom, Karol Hausman, Brian Ichter, Szymon
  Jakubczak, Tim Jones, Liyiming Ke, Sergey Levine, Adrian Li-Bell, Mohith
  Mothukuri, Suraj Nair, Karl Pertsch, Lucy~Xiaoyang Shi, James Tanner, Quan
  Vuong, Anna Walling, Haohuan Wang, and Ury Zhilinsky.
\newblock $\pi_0$: A vision-language-action flow model for general robot
  control.
\newblock \emph{arXiv preprint arXiv:2410.24164}, 2024.
\newblock URL \url{https://arxiv.org/abs/2410.24164}.

\bibitem[Brohan et~al.(2023)Brohan, Brown, Carbajal, Chebotar, Dabis, Finn,
  Gopalakrishnan, Hausman, Herzog, Hsu, et~al.]{brohan2023rt1}
Anthony Brohan, Noah Brown, Justice Carbajal, Yevgen Chebotar, Joseph Dabis,
  Chelsea Finn, Keerthana Gopalakrishnan, Karol Hausman, Alex Herzog, Jasmine
  Hsu, et~al.
\newblock Rt-1: Robotics transformer for real-world control at scale.
\newblock In \emph{Proceedings of Robotics: Science and Systems}, 2023.
\newblock \doi{10.15607/RSS.2023.XIX.025}.
\newblock URL \url{https://robotics-transformer1.github.io/}.

\bibitem[Chi et~al.(2023)Chi, Feng, Du, Xu, Cousineau, Burchfiel, and
  Song]{chi2023diffusion}
Cheng Chi, Siyuan Feng, Yilun Du, Zhenjia Xu, Eric Cousineau, Benjamin
  Burchfiel, and Shuran Song.
\newblock Diffusion policy: Visuomotor policy learning via action diffusion.
\newblock In \emph{Proceedings of Robotics: Science and Systems}, 2023.
\newblock \doi{10.15607/RSS.2023.XIX.026}.
\newblock URL \url{https://roboticsconference.org/2023/program/papers/026/}.

\bibitem[Cohen et~al.(2024)Cohen, Liu, Mooney, Tellex, and
  Watkins]{cohen2024survey}
Vanya Cohen, Jason~Xinyu Liu, Raymond Mooney, Stefanie Tellex, and David
  Watkins.
\newblock A survey of robotic language grounding: Tradeoffs between symbols and
  embeddings.
\newblock In \emph{International Joint Conference on Artificial Intelligence
  (IJCAI)}, 2024.

\bibitem[Di~Palo and Johns(2024)]{dipalo2024keypoint}
Norman Di~Palo and Edward Johns.
\newblock Keypoint action tokens enable in-context imitation learning in
  robotics.
\newblock In \emph{Proceedings of Robotics: Science and Systems}, 2024.
\newblock URL \url{https://arxiv.org/abs/2403.19578}.

\bibitem[Dong et~al.(2025)Dong, Liu, Li, Zhao, and Hao]{dong2025conditioning}
Zibin Dong, Yicheng Liu, Yinchuan Li, Hang Zhao, and Jianye Hao.
\newblock Conditioning matters: Training diffusion policies is faster than you
  think.
\newblock In \emph{Advances in Neural Information Processing Systems}, 2025.
\newblock URL \url{https://arxiv.org/abs/2505.11123}.

\bibitem[Driess et~al.(2025)Driess, Springenberg, Ichter, Yu, Li-Bell, Pertsch,
  Ren, Walke, Vuong, Shi, and Levine]{driess2025knowledge}
Danny Driess, Jost~Tobias Springenberg, Brian Ichter, Lili Yu, Adrian Li-Bell,
  Karl Pertsch, Allen~Z. Ren, Homer Walke, Quan Vuong, Lucy~Xiaoyang Shi, and
  Sergey Levine.
\newblock Knowledge insulating vision-language-action models: Train fast, run
  fast, generalize better.
\newblock \emph{arXiv preprint arXiv:2505.23705}, 2025.
\newblock URL \url{https://arxiv.org/abs/2505.23705}.

\bibitem[Du et~al.(2021)Du, Li, Sharma, Tenenbaum, and Mordatch]{du2021comet}
Yilun Du, Shuang Li, Yash Sharma, Joshua~B. Tenenbaum, and Igor Mordatch.
\newblock Unsupervised learning of compositional energy concepts.
\newblock In \emph{Advances in Neural Information Processing Systems},
  volume~34, 2021.
\newblock URL
  \url{https://proceedings.neurips.cc/paper/2021/hash/838aac83e00e8c5ca0f839c96d6cb3be-Abstract.html}.

\bibitem[Du et~al.(2023)Du, Durkan, Strudel, Tenenbaum, Dieleman, Fergus,
  Sohl-Dickstein, Doucet, and Grathwohl]{du2023reduce}
Yilun Du, Conor Durkan, Robin Strudel, Joshua~B. Tenenbaum, Sander Dieleman,
  Rob Fergus, Jascha Sohl-Dickstein, Arnaud Doucet, and Will~Sussman Grathwohl.
\newblock Reduce, reuse, recycle: Compositional generation with energy-based
  diffusion models and {MCMC}.
\newblock In \emph{International Conference on Machine Learning (ICML)}, 2023.

\bibitem[Duan et~al.(2017)Duan, Andrychowicz, Stadie, Ho, Schneider, Sutskever,
  Abbeel, and Zaremba]{duan2017one}
Yan Duan, Marcin Andrychowicz, Bradly~C. Stadie, Jonathan Ho, Jonas Schneider,
  Ilya Sutskever, Pieter Abbeel, and Wojciech Zaremba.
\newblock One-shot imitation learning.
\newblock In \emph{Advances in Neural Information Processing Systems},
  volume~30, 2017.
\newblock URL
  \url{https://proceedings.neurips.cc/paper/2017/hash/ba3866600c3540f67c1e9575e213be0a-Abstract.html}.

\bibitem[Fei et~al.(2025)]{fei2025liberoplus}
Senyu Fei et~al.
\newblock {LIBERO-Plus}: In-depth robustness analysis of vision-language-action
  models.
\newblock \emph{arXiv preprint}, 2025.

\bibitem[Finn et~al.(2017)Finn, Yu, Zhang, Abbeel, and Levine]{finn2017one}
Chelsea Finn, Tianhe Yu, Tianhao Zhang, Pieter Abbeel, and Sergey Levine.
\newblock One-shot visual imitation learning via meta-learning.
\newblock In \emph{Proceedings of the 1st Annual Conference on Robot Learning},
  volume~78 of \emph{Proceedings of Machine Learning Research}, pages 357--368.
  PMLR, 2017.
\newblock URL \url{https://proceedings.mlr.press/v78/finn17a.html}.

\bibitem[Gupta et~al.(2025)Gupta, Fu, Luo, Jiang, and Konidaris]{gupta2025deps}
Vedant Gupta, Haotian Fu, Calvin Luo, Yiding Jiang, and George Konidaris.
\newblock Learning parameterized skills from demonstrations.
\newblock In \emph{Advances in Neural Information Processing Systems}, 2025.
\newblock URL \url{https://arxiv.org/abs/2510.24095}.

\bibitem[Haldar et~al.(2024)Haldar, Peng, and Pinto]{haldar2024baku}
Siddhant Haldar, Zhuoran Peng, and Lerrel Pinto.
\newblock {BAKU}: An efficient transformer for multi-task policy learning.
\newblock In \emph{Advances in Neural Information Processing Systems},
  volume~37, 2024.
\newblock URL \url{https://arxiv.org/abs/2406.07539}.

\bibitem[He et~al.(2016)He, Zhang, Ren, and Sun]{he2016deep}
Kaiming He, Xiangyu Zhang, Shaoqing Ren, and Jian Sun.
\newblock Deep residual learning for image recognition.
\newblock In \emph{Proceedings of the IEEE Conference on Computer Vision and
  Pattern Recognition}, pages 770--778, 2016.
\newblock URL
  \url{https://openaccess.thecvf.com/content_cvpr_2016/html/He_Deep_Residual_Learning_CVPR_2016_paper.html}.

\bibitem[Ho and Ermon(2016)]{ho2016generative}
Jonathan Ho and Stefano Ermon.
\newblock Generative adversarial imitation learning.
\newblock In \emph{Advances in Neural Information Processing Systems},
  volume~29, pages 4565--4573, 2016.
\newblock URL
  \url{https://proceedings.neurips.cc/paper/2016/hash/cc7e2b878868cbae992d1fb743995d8f-Abstract.html}.

\bibitem[Ho et~al.(2020)Ho, Jain, and Abbeel]{ho2020denoising}
Jonathan Ho, Ajay Jain, and Pieter Abbeel.
\newblock Denoising diffusion probabilistic models.
\newblock In \emph{Advances in Neural Information Processing Systems},
  volume~33, pages 6840--6851, 2020.
\newblock URL
  \url{https://proceedings.neurips.cc/paper/2020/hash/4c5bcfec8584af0d967f1ab10179ca4b-Abstract.html}.

\bibitem[James et~al.(2018)James, Bloesch, and Davison]{james2018task}
Stephen James, Michael Bloesch, and Andrew~J. Davison.
\newblock Task-embedded control networks for few-shot imitation learning.
\newblock In \emph{Conference on Robot Learning (CoRL)}, 2018.

\bibitem[Janner et~al.(2022)Janner, Du, Tenenbaum, and
  Levine]{janner2022planning}
Michael Janner, Yilun Du, Joshua~B. Tenenbaum, and Sergey Levine.
\newblock Planning with diffusion for flexible behavior synthesis.
\newblock In \emph{Proceedings of the 39th International Conference on Machine
  Learning}, volume 162 of \emph{Proceedings of Machine Learning Research},
  pages 9902--9915. PMLR, 2022.
\newblock URL \url{https://proceedings.mlr.press/v162/janner22a.html}.

\bibitem[Kim et~al.(2025{\natexlab{a}})Kim, Finn, and Liang]{kim2025finetuning}
Moo~Jin Kim, Chelsea Finn, and Percy Liang.
\newblock Fine-tuning vision-language-action models: Optimizing speed and
  success.
\newblock \emph{arXiv preprint arXiv:2502.19645}, 2025{\natexlab{a}}.

\bibitem[Kim et~al.(2025{\natexlab{b}})Kim, Pertsch, Karamcheti, Xiao,
  Balakrishna, Nair, Rafailov, Foster, Sanketi, Vuong, Kollar, Burchfiel,
  Tedrake, Sadigh, Levine, Liang, and Finn]{kim2024openvla}
Moo~Jin Kim, Karl Pertsch, Siddharth Karamcheti, Ted Xiao, Ashwin Balakrishna,
  Suraj Nair, Rafael Rafailov, Ethan~P. Foster, Pannag~R. Sanketi, Quan Vuong,
  Thomas Kollar, Benjamin Burchfiel, Russ Tedrake, Dorsa Sadigh, Sergey Levine,
  Percy Liang, and Chelsea Finn.
\newblock Openvla: An open-source vision-language-action model.
\newblock In \emph{Proceedings of the 8th Conference on Robot Learning}, volume
  270 of \emph{Proceedings of Machine Learning Research}, pages 2679--2713.
  PMLR, 2025{\natexlab{b}}.
\newblock URL \url{https://proceedings.mlr.press/v270/kim25c.html}.

\bibitem[Liu et~al.(2023)Liu, Zhu, Gao, Feng, Liu, Zhu, and
  Stone]{liu2023libero}
Bo~Liu, Yifeng Zhu, Chongkai Gao, Yihao Feng, Qiang Liu, Yuke Zhu, and Peter
  Stone.
\newblock Libero: Benchmarking knowledge transfer for lifelong robot learning.
\newblock In \emph{Advances in Neural Information Processing Systems, Datasets
  and Benchmarks Track}, volume~36, 2023.
\newblock URL \url{https://arxiv.org/abs/2306.03310}.

\bibitem[Liu et~al.(2022)Liu, Li, Du, Torralba, and
  Tenenbaum]{liu2022composable}
Nan Liu, Shuang Li, Yilun Du, Antonio Torralba, and Joshua~B. Tenenbaum.
\newblock Compositional visual generation with composable diffusion models.
\newblock In \emph{European Conference on Computer Vision}, pages 423--439.
  Springer, 2022.
\newblock URL \url{https://arxiv.org/abs/2206.01714}.

\bibitem[Memmel et~al.(2025)Memmel, Berg, Chen, Gupta, and
  Francis]{memmel2025strap}
Marius Memmel, Jacob Berg, Bingqing Chen, Abhishek Gupta, and Jonathan Francis.
\newblock {STRAP}: Robot sub-trajectory retrieval for augmented policy
  learning.
\newblock In \emph{International Conference on Learning Representations
  (ICLR)}, 2025.

\bibitem[Mete et~al.(2024)Mete, Xue, Wilcox, Chen, and Garg]{mete2024quest}
Atharva Mete, Haotian Xue, Albert Wilcox, Yongxin Chen, and Animesh Garg.
\newblock {QueST}: Self-supervised skill abstractions for learning continuous
  control.
\newblock In \emph{Advances in Neural Information Processing Systems},
  volume~37, 2024.
\newblock URL \url{https://arxiv.org/abs/2407.15840}.

\bibitem[Netanyahu et~al.(2024)Netanyahu, Du, Bronars, Pari, Tenenbaum, Shu,
  and Agrawal]{netanyahu2024ftligm}
Aviv Netanyahu, Yilun Du, Antonia Bronars, Jyothish Pari, Joshua~B. Tenenbaum,
  Tianmin Shu, and Pulkit Agrawal.
\newblock Few-shot task learning through inverse generative modeling.
\newblock In \emph{Advances in Neural Information Processing Systems},
  volume~37, 2024.
\newblock URL \url{https://arxiv.org/abs/2411.04987}.

\bibitem[Ng and Russell(2000)]{ng2000algorithms}
Andrew~Y. Ng and Stuart~J. Russell.
\newblock Algorithms for inverse reinforcement learning.
\newblock In \emph{Proceedings of the Seventeenth International Conference on
  Machine Learning}, pages 663--670. Morgan Kaufmann, 2000.
\newblock URL \url{https://ai.stanford.edu/~ang/papers/icml00-irl.pdf}.

\bibitem[{Octo Model Team} et~al.(2024){Octo Model Team}, Ghosh, Walke,
  Pertsch, Black, Mees, Dasari, Hejna, Kreiman, Xu, Luo, Tan, Chen, Sanketi,
  Vuong, Xiao, Sadigh, Finn, and Levine]{octo2024}
{Octo Model Team}, Dibya Ghosh, Homer Walke, Karl Pertsch, Kevin Black, Oier
  Mees, Sudeep Dasari, Joey Hejna, Tobias Kreiman, Charles Xu, Jianlan Luo,
  You~Liang Tan, Lawrence~Yunliang Chen, Pannag Sanketi, Quan Vuong, Ted Xiao,
  Dorsa Sadigh, Chelsea Finn, and Sergey Levine.
\newblock Octo: An open-source generalist robot policy.
\newblock In \emph{Proceedings of Robotics: Science and Systems}, 2024.
\newblock \doi{10.15607/RSS.2024.XX.090}.
\newblock URL \url{https://octo-models.github.io/}.

\bibitem[{Physical Intelligence} et~al.(2025){Physical Intelligence}, Black,
  Brown, et~al.]{intelligence2025pi05}
{Physical Intelligence}, Kevin Black, Noah Brown, et~al.
\newblock $\pi_{0.5}$: a vision-language-action model with open-world
  generalization.
\newblock \emph{arXiv preprint arXiv:2504.16054}, 2025.

\bibitem[Pomerleau(1988)]{pomerleau1989alvinn}
Dean~A. Pomerleau.
\newblock Alvinn: An autonomous land vehicle in a neural network.
\newblock In \emph{Advances in Neural Information Processing Systems},
  volume~1, 1988.
\newblock URL
  \url{https://proceedings.neurips.cc/paper/1988/hash/812b4ba287f5ee0bc9d43bbf5bbe87fb-Abstract.html}.

\bibitem[Reuss et~al.(2024)Reuss, Pari, Agrawal, and Lioutikov]{reuss2024mode}
Moritz Reuss, Jyothish Pari, Pulkit Agrawal, and Rudolf Lioutikov.
\newblock Efficient diffusion transformer policies with mixture of expert
  denoisers for multitask learning.
\newblock \emph{arXiv preprint arXiv:2412.12953}, 2024.
\newblock URL \url{https://arxiv.org/abs/2412.12953}.

\bibitem[Reuss et~al.(2025)Reuss, Zhou, R{\"u}hle, Ya{\u{g}}murlu, Otto, and
  Lioutikov]{reuss2025flower}
Moritz Reuss, Hongyi Zhou, Marcel R{\"u}hle, {\"O}mer~Erdin{\c{c}}
  Ya{\u{g}}murlu, Fabian Otto, and Rudolf Lioutikov.
\newblock {FLOWER}: Democratizing generalist robot policies with efficient
  vision-language-action flow policies.
\newblock In \emph{Proceedings of the 9th Conference on Robot Learning}, 2025.
\newblock URL \url{https://arxiv.org/abs/2509.04996}.

\bibitem[Su et~al.(2024)Su, Liu, Wang, Tenenbaum, and Du]{su2024decomp}
Jocelin Su, Nan Liu, Yanbo Wang, Joshua~B. Tenenbaum, and Yilun Du.
\newblock Compositional image decomposition with diffusion models.
\newblock In \emph{International Conference on Machine Learning (ICML)}, 2024.

\bibitem[Vosylius and Johns(2025)]{vosylius2025instant}
Vitalis Vosylius and Edward Johns.
\newblock Instant policy: In-context imitation learning via graph diffusion.
\newblock In \emph{International Conference on Learning Representations}, 2025.
\newblock URL \url{https://openreview.net/forum?id=je3GZissZc}.

\bibitem[Wang et~al.(2024)Wang, Zhao, Du, Adelson, and Tedrake]{wang2024poco}
Lirui Wang, Jialiang Zhao, Yilun Du, Edward~H. Adelson, and Russ Tedrake.
\newblock Poco: Policy composition from and for heterogeneous robot learning.
\newblock In \emph{Proceedings of Robotics: Science and Systems}, 2024.
\newblock \doi{10.15607/RSS.2024.XX.127}.
\newblock URL \url{https://arxiv.org/abs/2402.02511}.

\bibitem[Wang et~al.(2025)Wang, Wang, Du, Sundaralingam, Yang, Chao,
  Perez-D'Arpino, Fox, and Shah]{wang2024itps}
Yanwei Wang, Lirui Wang, Yilun Du, Balakumar Sundaralingam, Xuning Yang, Yu-Wei
  Chao, Claudia Perez-D'Arpino, Dieter Fox, and Julie~A. Shah.
\newblock Inference-time policy steering through human interactions.
\newblock In \emph{IEEE International Conference on Robotics and Automation},
  2025.
\newblock URL \url{https://arxiv.org/abs/2411.16627}.

\bibitem[Wu and He(2018)]{wu2018group}
Yuxin Wu and Kaiming He.
\newblock Group normalization.
\newblock In \emph{Proceedings of the European Conference on Computer Vision},
  pages 3--19, 2018.
\newblock URL
  \url{https://openaccess.thecvf.com/content_ECCV_2018/html/Yuxin_Wu_Group_Normalization_ECCV_2018_paper.html}.

\bibitem[Xu et~al.(2022)Xu, Shen, Zhang, Lu, Zhao, Tenenbaum, and
  Gan]{xu2022prompting}
Mengdi Xu, Yikang Shen, Shun Zhang, Yuchen Lu, Ding Zhao, Joshua~B. Tenenbaum,
  and Chuang Gan.
\newblock Prompting decision transformer for few-shot policy generalization.
\newblock In \emph{Proceedings of the 39th International Conference on Machine
  Learning}, volume 162 of \emph{Proceedings of Machine Learning Research},
  pages 24631--24645. PMLR, 2022.
\newblock URL \url{https://proceedings.mlr.press/v162/xu22g.html}.

\bibitem[Zhang and Boularias(2024)]{zhang2024oneshot}
Xinyu Zhang and Abdeslam Boularias.
\newblock One-shot imitation learning with invariance matching for robotic
  manipulation.
\newblock In \emph{Proceedings of Robotics: Science and Systems}, 2024.
\newblock URL \url{https://arxiv.org/abs/2405.13178}.

\bibitem[Zheng et~al.(2024)Zheng, Cheng, {Daum\'e III}, Huang, and
  Kolobov]{zheng2024prise}
Ruijie Zheng, Ching-An Cheng, Hal {Daum\'e III}, Furong Huang, and Andrey
  Kolobov.
\newblock Prise: Llm-style sequence compression for learning temporal action
  abstractions in control.
\newblock In \emph{Proceedings of the 41st International Conference on Machine
  Learning}, 2024.
\newblock URL \url{https://arxiv.org/abs/2402.10450}.

\bibitem[Zhou et~al.(2020)Zhou, Jang, Kappler, Herzog, Khansari, Wohlhart, Bai,
  Kalakrishnan, Levine, and Finn]{zhou2020watch}
Allan Zhou, Eric Jang, Daniel Kappler, Alexander Herzog, Mohi Khansari, Paul
  Wohlhart, Yunfei Bai, Mrinal Kalakrishnan, Sergey Levine, and Chelsea Finn.
\newblock Watch, try, learn: Meta-learning from demonstrations and reward.
\newblock In \emph{International Conference on Learning Representations}, 2020.
\newblock URL \url{https://arxiv.org/abs/1906.03352}.

\bibitem[Ziebart et~al.(2008)Ziebart, Maas, Bagnell, and
  Dey]{ziebart2008maximum}
Brian~D. Ziebart, Andrew Maas, J.~Andrew Bagnell, and Anind~K. Dey.
\newblock Maximum entropy inverse reinforcement learning.
\newblock In \emph{Proceedings of the Twenty-Third AAAI Conference on
  Artificial Intelligence}, pages 1433--1438, 2008.
\newblock URL \url{https://www.aaai.org/Papers/AAAI/2008/AAAI08-227.pdf}.

\bibitem[Zitkovich et~al.(2023)Zitkovich, Yu, Xu, Xu, Xiao, Xia, Wu, Wohlhart,
  Welker, Wahid, Vuong, Vanhoucke, Tran, Soricut, Singh, Singh, Sermanet,
  Sanketi, Salazar, Ryoo, et~al.]{zitkovich2023rt2}
Brianna Zitkovich, Tianhe Yu, Sichun Xu, Peng Xu, Ted Xiao, Fei Xia, Jialin Wu,
  Paul Wohlhart, Stefan Welker, Ayzaan Wahid, Quan Vuong, Vincent Vanhoucke,
  Huong Tran, Radu Soricut, Anikait Singh, Jaspiar Singh, Pierre Sermanet,
  Pannag~R. Sanketi, Grecia Salazar, Michael~S. Ryoo, et~al.
\newblock Rt-2: Vision-language-action models transfer web knowledge to robotic
  control.
\newblock In \emph{Proceedings of the 7th Conference on Robot Learning}, volume
  229 of \emph{Proceedings of Machine Learning Research}, pages 2165--2183.
  PMLR, 2023.
\newblock URL \url{https://proceedings.mlr.press/v229/zitkovich23a.html}.

\end{thebibliography}
}

\newpage
\appendix
\section{Composition experiments}
\label{app:composition}

\subsection{Ways to combine two relations in object rearrangement}
\label{app:e1-three-level}

Section~\ref{sec:num_concepts_results} compares two ways to combine two trained relations on held-out compositions. This section gives the setup, a third way, and the results for each composition.

\paragraph{Models.} For this experiment we trained two models on a regenerated dataset of $18{,}000$ single-relation states ($1{,}500$ for each of the $12$ training relations), each for $10^5$ steps with batch size $64$, an encoder of width $128$, and a denoiser of width $1024$: a $K{=}2$ model with latents of size $L{=}32$, and a $K{=}1$ model with the same total latent size ($L{=}64$). Both generate states that satisfy the trained relations in at least $99.9\%$ of cases, so capacity does not limit either of them.

\paragraph{Ways to combine.} Each held-out composition needs two trained relations. We encode a set of four demonstrations of each relation, separately, and compare three ways to combine them. (i) We average the two $K{=}1$ latents and denoise with the result. (ii) At each denoising step, we predict the noise once with each $K{=}1$ latent and average the two predictions. (iii) We encode each set with the $K{=}2$ model, keep from each the latent that holds its relation, and add the two noise predictions, as this model does in training. Every cell uses $1000$ generated states.

\paragraph{Choosing the latent in (iii).} Which of the two latents holds a relation depends on the trained model. We find it by trying every pairing of one latent from each set, on a second set of demonstrations of each relation. For the model reported here, pairing the second latent of each set succeeds in $0.99$ of these trials, and every other pairing in at most $0.23$. Because this choice looks at success on the held-out composition, (iii) shows what the encoder learned. It is not something COIN does at test time. A second $K{=}2$ model, trained the same way, separated the relations less cleanly and reached $0.90$ with (iii).

\begin{table}[h]
\centering
\small
\begin{tabular}{lcccc}
\toprule
Held-out composition & (i) & (ii) & (iii) \\
\midrule
circle right of triangle $\wedge$ square above triangle & $0.34$ & $0.70$ & $0.99$ \\
triangle right of square $\wedge$ circle above square & $0.30$ & $0.71$ & $0.99$ \\
square right of circle $\wedge$ triangle above circle & $0.36$ & $0.70$ & $0.96$ \\
\midrule
Mean & $0.33$ & $0.70$ & $0.98$ \\
\bottomrule
\end{tabular}
\vspace{7pt}
\caption{\textbf{Three ways to combine two relations} on the three held-out compositions of the object-rearrangement domain ($1000$ generated states per cell): (i) average the latents, (ii) average the noise predictions, (iii) add the noise predictions of the latents that hold each relation. Conditioning on either relation alone succeeds in $0.17$--$0.22$ of cases.}
\label{tab:compose_rule_full}
\end{table}

Two further comparisons support the result. A $K{=}1$ model given demonstrations of the composition itself, instead of each relation separately, reaches only $0.43$--$0.52$. Single-latent encoders trained with a metric-learning or variational objective reach at most $0.76$ with (i) or (ii). Combining noise predictions is therefore what lets two separately inferred relations combine.

\subsection{Task latents on LIBERO}
\label{app:latent-analysis}

\paragraph{What the task latent encodes.} On the full-data checkpoint ($K{=}1$, $L{=}128$, $95.1\%$ on LIBERO-90), $21$ of $22$ task-factor values (verbs, objects, receptacles, and spatial relations) are linearly decodable from the task latent on held-out tasks. A single demonstration identifies its task among all $90$ in every one of $4500$ trials, while the initial object poses of the demonstration are not decodable ($R^2 = -0.05$): the latent describes the task, not the episode.

\paragraph{Latent arithmetic.} We use a policy trained on LIBERO-90 with ten tasks held out, each of which combines an object and a receptacle that appear in training but never together (Appendix~\ref{app:comp-split}). For ``put the butter in the basket'', we add the latents of butter-in-tray and sauce-in-basket, subtract the latent of sauce-in-tray, and condition the frozen policy on the result. It succeeds in $20$ of $30$ rollouts, whereas conditioning on the held-out task's own demonstrations succeeds in none of $30$. 

\paragraph{Latent editing.} Each edit moves a task's placement from location $A$ to location $B$. The edit vector is the average of $z_Q - z_P$ over other training-task pairs $(P, Q)$ in the same scene that differ only in placing at $B$ instead of $A$; the edited task and its target are never among these pairs, and the conditioning demonstrations never show the edited goal. Over five edits ($10$ rollouts each), the edited latent achieves the new placement in $16$ of $50$ rollouts, against $3$ of $50$ unedited and $5$ of $50$ for random vectors of the same norm. For example, an edit turns ``put the bowl on the plate'' into putting the bowl on top of the cabinet, a goal its conditioning never demonstrated.

\subsection{Few-shot adaptation on a compositional split}
\label{app:comp-split}

LIBERO's standard held-out tasks (indices $80$--$89$) cluster in a few scenes. We therefore also built a compositional split: ten LIBERO-90 tasks, spread over nine scenes, whose object--receptacle combination never appears in the remaining $80$ training tasks while each individual object, receptacle, relation, verb, and scene does. Zero-shot success on these tasks is about $7\%$. Under the few-shot protocol of Appendix~\ref{app:libero-fewshot}, one demonstration per task lifts COIN to $48\%$, close to the $52.3\%$ it reaches on the standard held-out tasks, and five demonstrations reach $58\%$.

\section{LIBERO: baselines and ablations}
\label{app:libero-baselines}

\subsection{Baselines and parameter counts}
\label{app:baseline-arch}

Every baseline we trained shares COIN's policy: the transformer denoiser and per-view ResNet visual encoders of Appendix~\ref{app:libero-arch}, trained from random initialization with the same data processing and recipe. Only the conditioning pathway differs (Table~\ref{tab:baseline-arch}).
\begin{itemize}
\item \textbf{Task label} looks up a learned embedding of the ground-truth task index and projects it into the place of COIN's task latent.
\item \textbf{Language} embeds the instruction with T5-base and projects it into the same place. The frozen variant computes the embedding once with a frozen encoder; the trainable variant fine-tunes the T5 encoder end-to-end with the policy.
\item \textbf{TecNets-style} uses COIN's demonstration encoder with the TecNets recipe~\citep{james2018task}: an L2-normalized $128$-dimensional embedding trained with a hinge-margin metric loss, averaged over demonstrations.
\item \textbf{Variational} uses COIN's encoder with a Gaussian output, adds a KL penalty (weight $10^{-4}$) to the denoising loss, samples during training, and uses the mean at evaluation.
\item \textbf{In-context} has no demonstration encoder: the policy's observation encoder embeds a strided subset of the demonstration frames, and the denoiser attends to them as conditioning tokens.
\item \textbf{Concatenation} encodes $K{=}2$ latents and concatenates them into one denoiser input instead of summing two noise predictions.
\item \textbf{Test-time optimization} follows FTL-IGM~\citep{netanyahu2024ftligm}: it optimizes a task latent against the frozen pretrained policy's denoising loss on the $k$ demonstrations for up to $1500$ gradient steps, initialized either randomly or at the encoder's output, and we report the best of a grid of three learning rates and four step counts.
\end{itemize}
We also fine-tune $\pi_0$~\citep{black2024pi0} ourselves with its official openpi recipe (Appendix~\ref{app:compute}). MoDE~\citep{reuss2024mode} is a language-conditioned diffusion policy whose denoiser is a mixture of expert transformers routed by noise level; it is the strongest diffusion policy reported on LIBERO-90 trained from scratch, and we quote its published results.

\begin{table}[h]
\centering
\footnotesize
\setlength{\tabcolsep}{3pt}
\begin{tabular}{lp{6.2cm}cc}
\toprule
Model & Conditioning & Cond.\ module & Total \\
\midrule
COIN, ResNet-50 (full data) & demonstrations $\to$ MLP encoder $\to$ task latent & $11.6$M & $471.0$M \\
COIN, ResNet-18 (few-shot base) & same & $11.5$M & $445.8$M \\
Language, frozen T5 (ResNet-50) & frozen T5-base embedding $+$ linear projection & $0.3$M & $459.7$M \\
Language, trainable T5 (ResNet-18) & T5-base encoder fine-tuned end-to-end & $134.3$M & $568.8$M \\
Task label (ResNet-18) & $90$-entry embedding table $+$ projection & $0.1$M & $434.4$M \\
In-context (ResNet-18) & demonstration frames as conditioning tokens & $0.03$M & $434.4$M \\
Variational (ResNet-18) & COIN's encoder with a Gaussian output and KL penalty & $11.6$M & $445.9$M \\
TecNets-style (ResNet-18) & L2-normalized embedding, metric loss, averaged & $1.7$M & $436.1$M \\
Concatenation (ResNet-18) & two latents concatenated into one denoiser input & $11.5$M & $445.8$M \\
\midrule
$\pi_0$ (our fine-tune) & language and vision, flow-matching action expert & --- & $3.3$B \\
MoDE$^\dagger$ & language, mixture-of-experts diffusion transformer & --- & $277$--$460$M \\
OpenVLA$^\dagger$ & language and vision, autoregressive action tokens & --- & $7$B \\
\bottomrule
\end{tabular}
\vspace{7pt}
\caption{\textbf{Baseline architectures and parameter counts.} Rows above the rule share COIN's denoiser and visual encoders; only the conditioning pathway differs. ``Total'' is the exact parameter count of the trained checkpoint. The frozen T5-base encoder of the frozen-language row ($134.3$M) is applied once to the $90$ instructions and is not part of the trained policy. $^\dagger$Quoted from the original publications.}
\label{tab:baseline-arch}
\end{table}

\subsection{Number of concept latents}
\label{app:k-ablation}

All LIBERO results use $K{=}1$. At matched latent capacity, $K{=}2$ ($L{=}64$) performs on par with $K{=}1$ ($L{=}128$) on LIBERO-90: $94.4$ vs.\ $95.1$, and the sign of the gap flips under a second training seed. With more than one latent on LIBERO, the latents learn the same function.

LIBERO's own task definitions explain why there is little to compose. Table~\ref{tab:bddl_census} counts the goal conditions of every task with the benchmark's goal parser: $79$ of the $90$ LIBERO-90 tasks have a single goal condition, and each of the remaining $11$ is trained with its own $50$ demonstrations. 

\begin{table}[h]
\centering
\small
\begin{tabular}{lcccc}
\toprule
Suite & Tasks & 1 goal condition & 2 goal conditions & 3 goal conditions \\
\midrule
LIBERO-90 & 90 & 79 & 11 & 0 \\
LIBERO-Long & 10 & 1 & 8 & 1 \\
LIBERO-Goal, -Spatial, -Object & 30 & 30 & 0 & 0 \\
\bottomrule
\end{tabular}
\vspace{7pt}
\caption{\textbf{Goal conditions per task in the LIBERO suites}, counted with the benchmark's goal parser over the shipped task definitions (one condition is one predicate in the task's goal conjunction).}
\label{tab:bddl_census}
\end{table}

\subsection{Shared instructions}
\label{app:prompt-ambiguity}
\label{app:prompt-buckets}

\begin{figure}[h]
    \centering
    \includegraphics[width=0.8\linewidth]{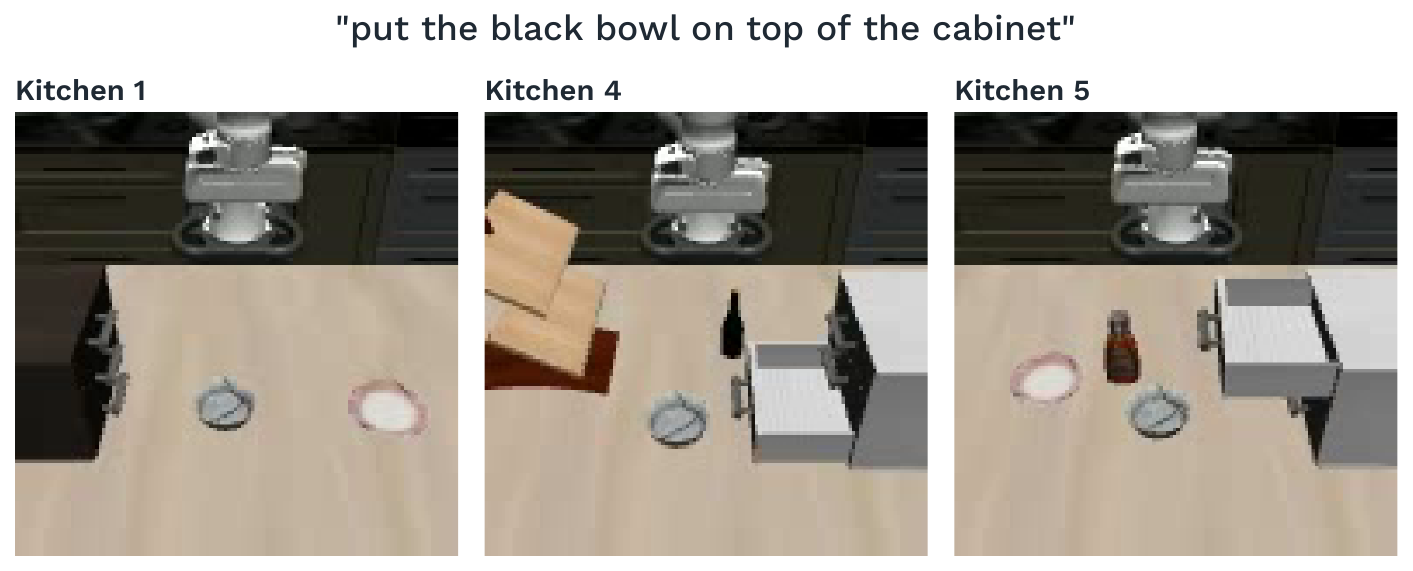}
    \caption{\textbf{Same instruction, different scenes.} ``Put the black bowl on top of the cabinet'' appears in several LIBERO kitchens with different layouts; a demonstration shows how the task is done in a given scene.}
    \label{fig:app_same_prompt_scenes}
\end{figure}

\begin{figure}[h]
    \centering
    \includegraphics[width=0.6\linewidth]{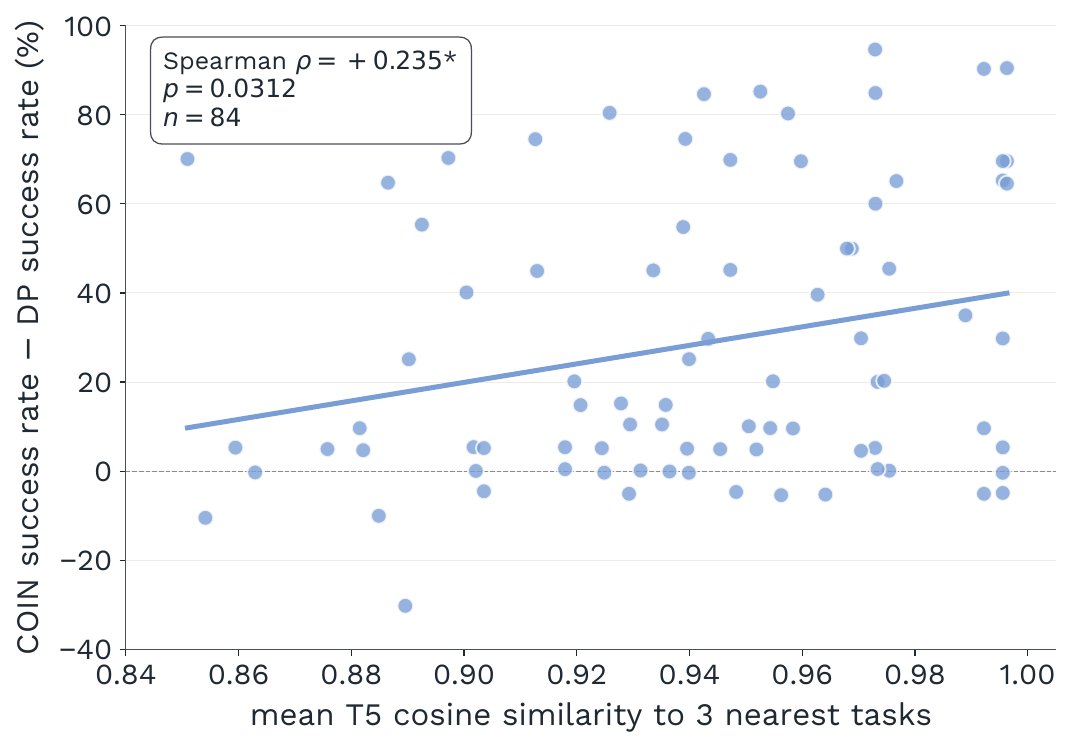}
    \caption{\textbf{COIN helps more when instructions have similar neighbors.} Each point is a LIBERO-90 task: the $x$-axis is the mean T5 cosine similarity between its instruction and its three nearest neighbors; the $y$-axis is COIN's success minus the language policy's. The plot covers the $84$ tasks whose similarity exceeds $0.85$. The correlation is weak but significant and not causal.}
    \label{fig:app_rescue_vs_textsim}
\end{figure}

Many LIBERO-90 instructions recur across scenes with different layouts (Figure~\ref{fig:app_same_prompt_scenes}). Grouping tasks by how many other tasks share their exact instruction ($62$, $16$, and $12$ tasks share it with $0$, $1$, and $2$ or more others), COIN reaches $96$, $94$, and $97\%$; $\pi_0$ reaches $96$, $98$, and $79\%$; and the language-conditioned Diffusion Policy reaches $70$, $66$, and $52\%$ (Figure~\ref{fig:mechanisms}b). $\pi_0$ and the language policy do worst on the most shared instructions, while COIN does not degrade. Across tasks, COIN's advantage over the language policy grows with how similar a task's instruction is to its nearest neighbors (Figure~\ref{fig:app_rescue_vs_textsim}). Instruction sharing does not explain the whole gap, however: a task-label policy, which identifies every task perfectly, does no better than the language policy ($66.2$ vs.\ $64.5$).

\subsection{Test-time optimization}
\label{app:tto}

We optimize a task latent against the frozen LIBERO-80 policy on the $10$ held-out tasks, without fine-tuning. From one and five demonstrations, the best optimization reaches $22\%$ and $31\%$, after about $10$ to $19$ minutes per task on an A100 GPU; the encoder's output alone reaches $3\%$ and $7\%$. Fine-tuning COIN on the same demonstrations reaches $52.3\%$ and $77.5\%$, and optimizing the latent on top of the fine-tuned model changes success by at most $2.5$ points.

\section{Full-data LIBERO-90}
\label{app:libero-full}

\paragraph{Main result.} COIN with a ResNet-50 visual encoder reaches $96.4$, $96.6$, and $96.7\%$ on LIBERO-90 over three training seeds ($96.6 \pm 0.2$; $90$ tasks $\times$ $20$ rollouts, DDIM-$10$, fixed epoch $19$). The $95\%$ confidence interval of a single evaluation is $[94.7, 97.9]$.

\paragraph{Sampler.} Sampler choice shifts absolute success (DDPM with $100$ steps scores $89.0$ against $95.1$ for DDIM with $10$ steps on the same checkpoint), so every comparison in this paper holds the sampler fixed.

\paragraph{The $\pi_0$ comparison.}
\label{app:pi0-protocol}
$\pi_0$ has no published LIBERO-90 result. We fine-tuned it on LIBERO-80 with the official recipe (Appendix~\ref{app:compute}). Evaluated under our protocol on the $80$ tasks, it reaches $92.3\%$, against $92.6\%$ for COIN trained on the same $80$ tasks: a tie.

\paragraph{Published results.} Table~\ref{tab:l90-published} collects the published LIBERO-90 results we are aware of. The quoted entries follow their own protocols. COIN exceeds every published result that does not use robot-data pretraining, while itself training from random initialization.

\begin{table}[h]
\centering
\footnotesize
\setlength{\tabcolsep}{3pt}
\begin{tabular}{lcccc}
\toprule
Method & LIBERO-90 & Params & Pretraining & Protocol (as stated) \\
\midrule
$\pi_{0.5}$-KI$^\dagger$~\citep{driess2025knowledge} & $96.0$ & ${\sim}3$B & vision-language $+$ robot data & not stated \\
MoDE$^\dagger$~\citep{reuss2024mode} & $95.0$ & $277$--$460$M & ${\sim}200$k robot trajectories & several seeds \\
FLOWER$^\dagger$~\citep{reuss2025flower} & $94.7 \pm 1.0$ & $947$M & vision-language $+$ robot data & $50$ trials, $3$ seeds \\
$\pi_{0.5}$-KI, no robot data$^\dagger$~\citep{driess2025knowledge} & $92.7$ & ${\sim}3$B & vision-language & not stated \\
MoDE, from scratch$^\dagger$~\citep{reuss2024mode} & $91.0$ & $277$M & none & several seeds \\
BAKU$^\dagger$~\citep{haldar2024baku} & $90.0$ & --- & none & paper protocol \\
QueST$^\dagger$~\citep{mete2024quest} & $88.6 \pm 0.4$ & ${\sim}20$M & none & $40$ rollouts, $4$ seeds \\
\midrule
COIN (ResNet-50) & $96.6 \pm 0.2$ & $0.47$B & none (random initialization) & $20$ rollouts, $3$ seeds \\
\bottomrule
\end{tabular}
\vspace{7pt}
\caption{\textbf{Published LIBERO-90 results.} $^\dagger$Quoted from the original publications under their own protocols.}
\label{tab:l90-published}
\end{table}

\section{Few-shot protocol and results}
\label{app:libero-fewshot}

\paragraph{Protocol.} We pretrain COIN ($K{=}1$, $L{=}128$, ResNet-18) on LIBERO-80 (task indices $0$--$79$) with the full-data recipe and use epoch $19$ as the base for every held-out task (indices $80$--$89$). Each method is fine-tuned on $k$ demonstrations per held-out task with a cosine schedule over $1000$ epochs, so the learning rate stays within $3\%$ of its peak of $10^{-4}$ through the evaluated epochs; we evaluate with $20$ rollouts per task at two fixed epochs ($49$ and $99$) and report the mean of the two. The demonstrations are drawn with a recorded seed; COIN, the trainable-language policy, and the TecNets-style policy share draws at one and five demonstrations where stated below. COIN's encoder conditions only on the run's own $k$ demonstrations; with one demonstration it fills both context slots.

\begin{table}[h]
\centering
\small
\begin{tabular}{lccccc}
\toprule
Demonstrations per task & 1 & 5 & 10 & 25 & 50 \\
\midrule
COIN & $52.3 \pm 4.4$ & $77.5 \pm 0.3$ & $78.1 \pm 0.1$ & $83.1 \pm 1.6$ & $84.5$ \\
Language (trainable T5) & $39.8$ & $67.2 \pm 0.4$ & $68.5 \pm 1.8$ & $81.4 \pm 1.4$ & $77.5$ \\
$\pi_0$, fine-tuned & $36.5$ & $59.5$ & $72.0$ & $77.5$ & $86.5$ \\
\bottomrule
\end{tabular}
\vspace{7pt}
\caption{\textbf{Few-shot success across budgets} on the $10$ held-out tasks. $\pm$: spread over demonstration draws.}
\label{tab:fewshot_budgets}
\end{table}

\paragraph{Comparison with $\pi_0$.}
\label{app:fewshot-stats}
COIN leads at every budget up to $25$ demonstrations. Extending the one- and five-demonstration evaluations to $50$ rollouts per task gives $52.7$ vs.\ $32.2$ and $75.5$ vs.\ $55.4$ (both $p = 0.0098$).

\paragraph{Comparison with the language policy.}
\label{app:t5-cells}
At five and ten demonstrations both methods use the same two demonstration draws. COIN leads by $10.4$ points at five ($p \approx 0.001$) and by $9.6$ at ten ($p \approx 0.03$); the two are tied at $25$.

\paragraph{Other few-shot baselines.} Without fine-tuning, both the TecNets-style encoder and COIN's encoder are near zero on these tasks. The in-context policy reaches $38.5$ at one demonstration and $70.5$ at five, and the task-label policy $25.3$ and $65.5$.

\paragraph{Demonstration draws.} With one demonstration, which demonstration is drawn moves COIN's success by several points, so we average over draws where we have them.

\subsection{What fine-tuning changes}
\label{app:fewshot-drift}

\begin{figure}[h]
    \centering
    \includegraphics[width=0.52\linewidth]{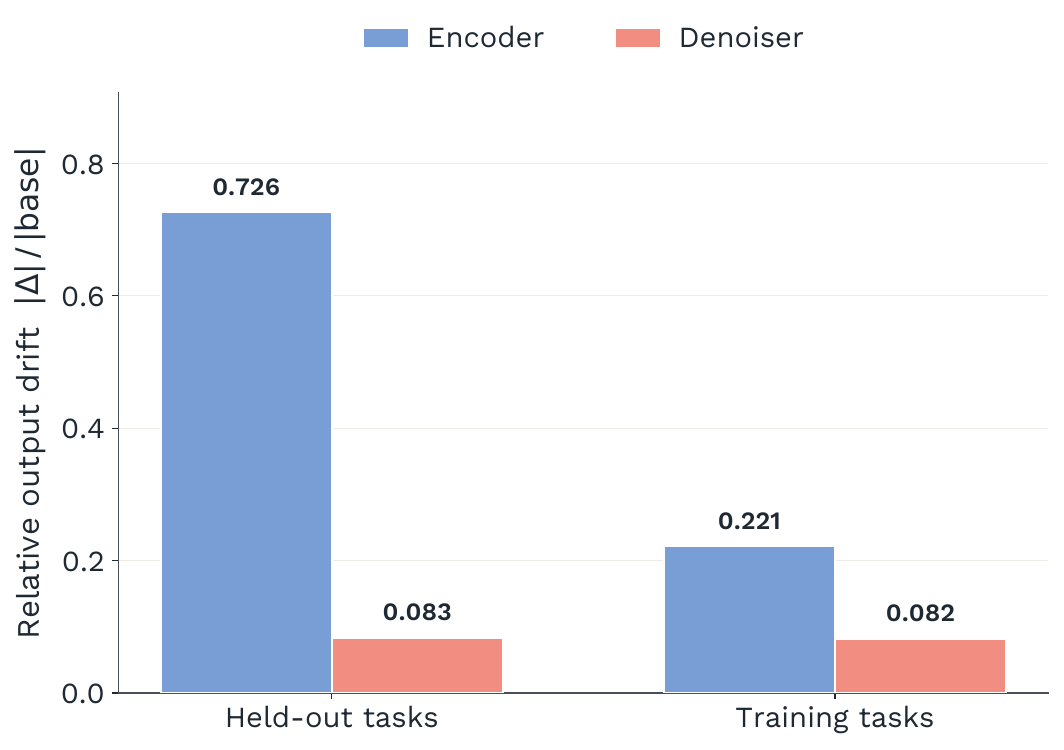}
    \caption{\textbf{Fine-tuning mainly changes the encoder.} Each bar is the relative change of a module's output on fixed inputs, $\|f_{\mathrm{ft}}(x)-f_{\mathrm{base}}(x)\|/\|f_{\mathrm{base}}(x)\|$, between the pretrained model and the model fine-tuned on five demonstrations per held-out task. For the encoder, $x$ is a demonstration and the output its task latent; for the denoiser, $x$ is a fixed latent, observation, diffusion step, and noisy action, and the output its noise prediction. Inputs come from held-out tasks (left) or training tasks (right).}
    \label{fig:app_drift}
\end{figure}

Figure~\ref{fig:app_drift} measures where fine-tuning acts. After fine-tuning on five demonstrations per held-out task, we give the pretrained and the fine-tuned model the same inputs and measure how far each module's output moves. The encoder's task latents move far more than the denoiser's noise predictions, especially on held-out tasks: fine-tuning mostly re-maps the new tasks' demonstrations to new latents and leaves the denoiser, which turns a latent into actions, nearly unchanged. Figure~\ref{fig:libero_fewshot}b shows the same from the other side: freezing the denoiser performs comparably to full fine-tuning, whereas freezing the demonstration encoder hurts, most of all with few demonstrations.

\subsection{Backbone, regularization, and encoder hyperparameters}
\label{app:regularization-backbone}
\label{app:latent-sweeps}

\begin{figure}[h]
    \centering
    \includegraphics[width=0.6\linewidth]{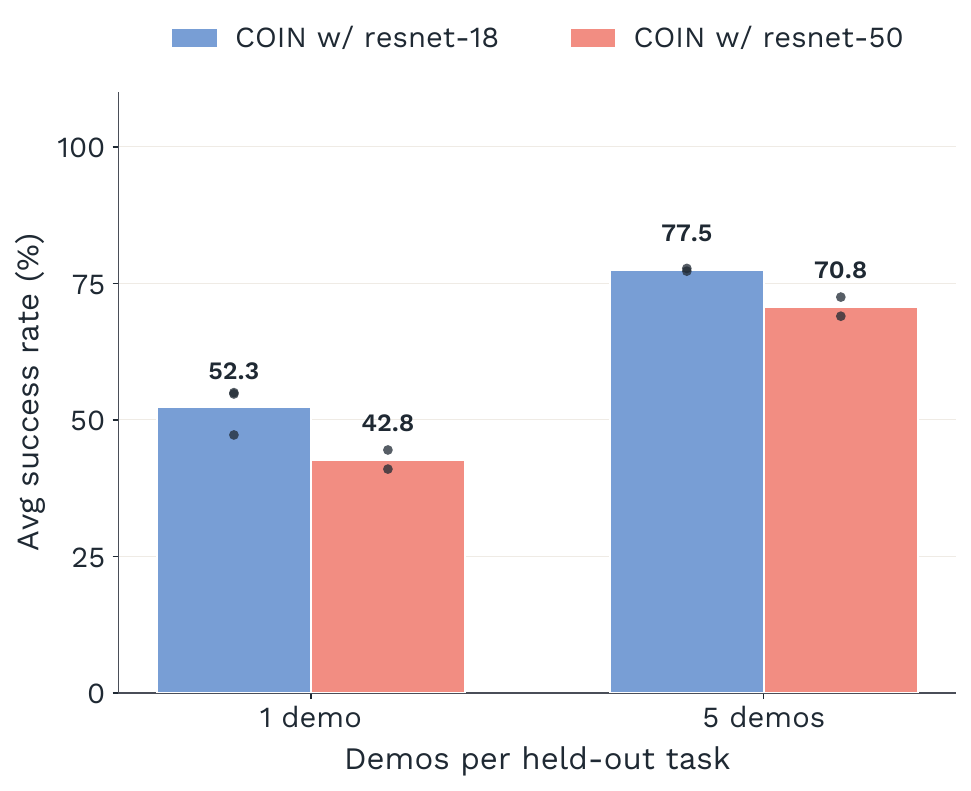}
    \caption{\textbf{Visual backbone in few-shot fine-tuning.} Success of COIN with a ResNet-18 or a ResNet-50 visual encoder, pretrained on LIBERO-80 and fine-tuned on one or five demonstrations per held-out task. Bars are means over demonstration draws; dots are the individual draws.}
    \label{fig:app_rn18_vs_rn50}
\end{figure}

A larger visual backbone does not help few-shot adaptation. Figure~\ref{fig:app_rn18_vs_rn50} runs the same few-shot protocol with COIN's per-camera visual encoder set to ResNet-18 or ResNet-50: the smaller backbone adapts better from both one and five demonstrations, so all few-shot experiments use ResNet-18, while the full-data results use ResNet-50. Mild dropout on image features leaves full-data success unchanged, while stronger dropout hurts.

\begin{figure}[h]
    \centering
    \includegraphics[width=0.5\linewidth, trim=432 0 0 0, clip]{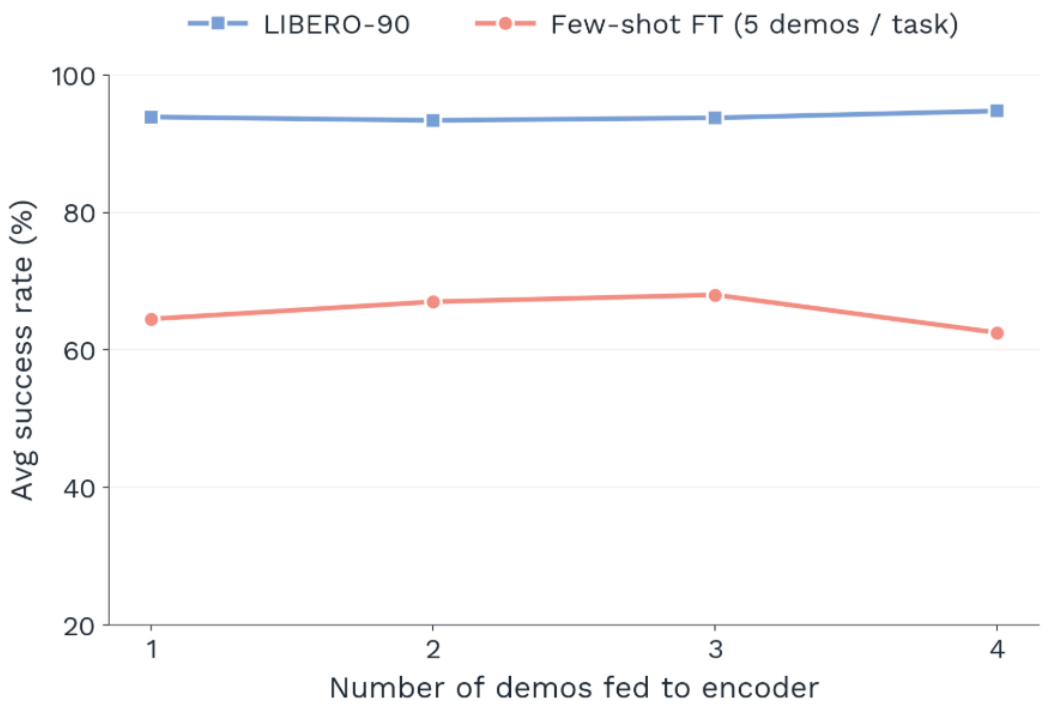}
    \caption{\textbf{Number of context demonstrations.} Increasing the number of demonstrations fed to the encoder has little effect on either full-data or few-shot performance.}
    \label{fig:app_n_sweep}
\end{figure}

\section{Robustness and the cost of demonstrations}
\label{app:mode-causal}

\begin{figure}[h]
    \centering
    \begin{minipage}[b]{0.40\linewidth}
    \centering
    \includegraphics[width=\linewidth]{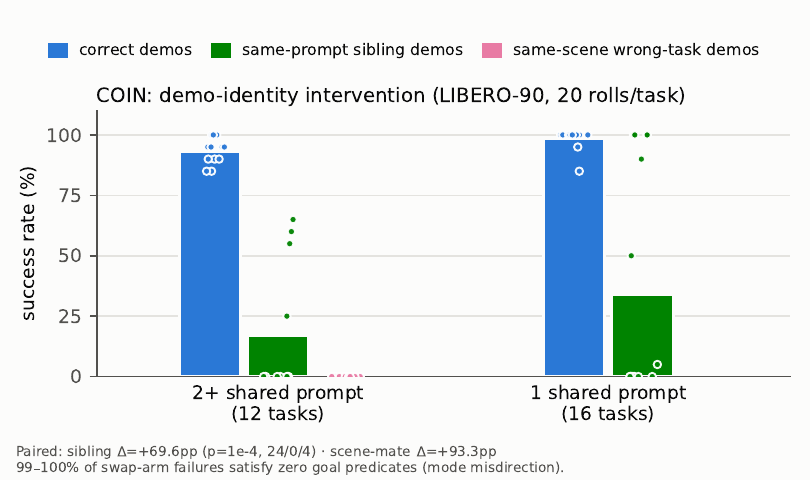}
    \captionof{figure}{\textbf{Wrong demonstrations.} Correct (C), same-instruction other-scene (S), and same-scene other-task (X) demonstrations; bars are task means with per-task points.}
    \label{fig:app_m2_causal}
    \end{minipage}\hfill
    \begin{minipage}[b]{0.56\linewidth}
    \centering
    \includegraphics[width=\linewidth]{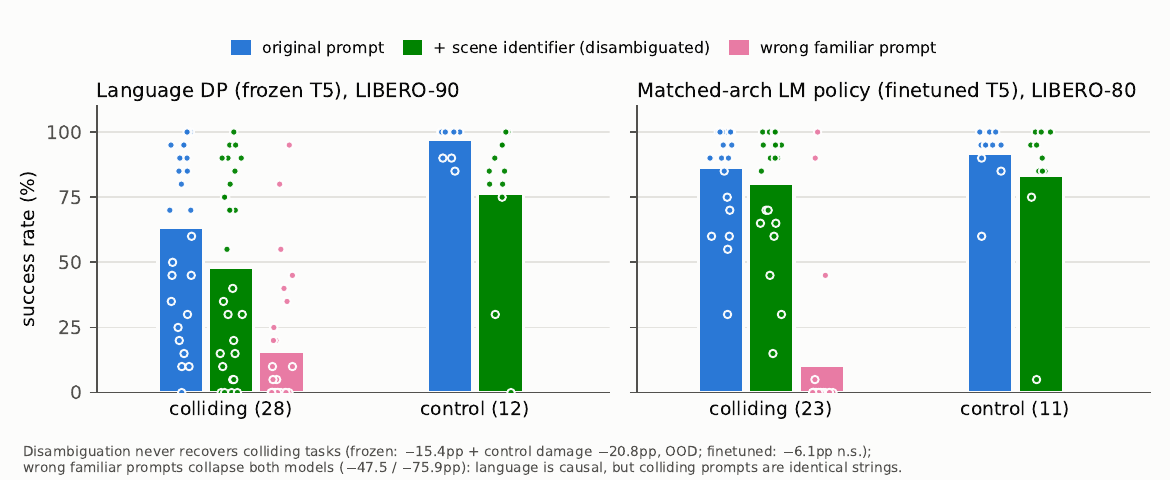}
    \captionof{figure}{\textbf{Wrong instructions.} Original (O), scene-disambiguated (D), and wrong but familiar (W) instructions, for the frozen-language policy and the trainable-language policy.}
    \label{fig:app_m1_language}
    \end{minipage}
\end{figure}

\paragraph{Wrong demonstrations.} We use the $28$ LIBERO-90 tasks whose instruction is shared with at least one other task. Conditioning only on demonstrations of the task with the same instruction in another scene drops success from $96.4\%$ to $26.8\%$; conditioning only on demonstrations of a different task in the same scene drops it from $93.3\%$ to $0.0\%$ ($12$ tasks with such a partner). The failures are coherent executions of the other task (Figure~\ref{fig:app_m2_causal}). When only one of the two context demonstrations is wrong, success drops from $96.3\%$ to $53.2\%$ (same instruction, other scene) and $28.9\%$ (same scene, other task).

\paragraph{Wrong instructions.} Language conditioning is equally sensitive. Replacing the instruction with a familiar but wrong one drops the frozen-language policy from $63.4\%$ to $15.9\%$ on the shared-instruction tasks, and the trainable-language policy from $86.3\%$ to $10.4\%$ on the $23$ such tasks in its LIBERO-80 training set. Appending scene names to shared instructions does not help either policy (Figure~\ref{fig:app_m1_language}).

\paragraph{Degraded demonstrations.}
\label{app:corruption}
We corrupt the correct demonstration on all $90$ LIBERO-90 tasks with a fixed context pair per task (Table~\ref{tab:corruption}). Truncation keeps the first fraction of every stream of the demonstration (at least $12$ frames); frame dropping keeps every second frame across the whole demonstration; pixel noise adds Gaussian noise ($\sigma = 25$ on $8$-bit images) to both cameras in every frame.

\begin{table}[h]
\centering
\small
\begin{tabular}{lc}
\toprule
Context demonstration & Success \\
\midrule
clean & $95.1$ \\
first $75\%$ of frames & $77.7$ \\
first $50\%$ of frames & $37.4$ \\
first $25\%$ of frames & $21.3$ \\
every second frame & $59.9$ \\
\bottomrule
\end{tabular}
\vspace{7pt}
\caption{\textbf{Degraded demonstrations} on LIBERO-90.}
\label{tab:corruption}
\end{table}

\subsection{LIBERO-Plus}
\label{app:libero-plus}

\begin{table}[h]
\centering
\small
\begin{tabular}{lcc}
\toprule
Conditioning & Clean & Perturbed \\
\midrule
language (trainable T5) & $85.0$ & $51.8$ \\
task label & $80.5$ & $50.0$ \\
\textbf{COIN} & $\mathbf{90.8}$ & $\mathbf{60.5}$ \\
\bottomrule
\end{tabular}
\vspace{7pt}
\caption{\textbf{LIBERO-Plus.} Success on $20$ LIBERO-90 tasks with and without robot initial-pose perturbations.}
\label{tab:libero_plus}
\end{table}

\subsection{STRAP retrieval}
\label{app:strap}

We implement STRAP~\citep{memmel2025strap} as published except for segmentation. Each target demonstration is split at every opening or closing of the gripper (segments shorter than $20$ frames are merged into a neighbor), instead of with UVD. Each segment is embedded with DINOv2-base features of the third-person camera and matched against the LIBERO-80 pretraining demonstrations with subsequence dynamic time warping (cosine distance), and the $100$ best-matching sub-trajectories per target task are added to the fine-tuning data; retrieved segments keep the identity of their source task. With one target demonstration, adding retrieved data gives COIN $58.5\%$, below the $71.5\%$ of fine-tuning on the target demonstration alone for the same number of batches; with five, it makes no significant difference. On the same retrieved data, the language-conditioned policy reaches only $6.0\%$ with one target demonstration.

\section{Domain and training details}
\label{app:training-details}

\subsection{Object rearrangement}
\label{app:obj-rearr}

Each scene contains three objects (a circle, a triangle, and a square) with continuous positions, and the policy generates all object positions in one step. Training data and splits follow \citet{netanyahu2024ftligm}: the $12$ training concepts are ``A right of B'' and ``A above B'' for ordered pairs of objects, and the held-out tasks are five compositions of two training relations and five novel concepts (four diagonal relations and the three objects equally spaced on a circle), each given by five demonstrations. The encoder is a two-layer MLP (hidden width $128$) feeding a shared head (hidden width $1024$) that emits $K$ latents of size $L{=}32$; the denoiser is an MLP. Accuracy is the fraction of generated states that satisfy the task's predicates, and a composition counts only if both relations hold in the same state. Table~\ref{tab:obj-rearr-hp} lists the hyperparameters.

\begin{table}[h]
\centering
\small
\caption{Object rearrangement hyperparameters.}
\label{tab:obj-rearr-hp}
\begin{tabular}{ll}
\toprule
Encoder hidden width / head hidden width & $128$ / $1024$ \\
Number of concept latents $K$ / latent size $L$ & $2$ / $32$ \\
Denoiser & MLP, single step \\
Diffusion steps & $100$, cosine $\beta$ schedule, $\epsilon$-prediction \\
Loss & $\ell_2$ on $\epsilon$, action weight $10$ \\
Batch size & $32$, gradient accumulation $2$ (effective $64$) \\
Optimizer / learning rate & Adam, $2\times 10^{-4}$ \\
EMA decay / training steps & $0.995$ / $2\times 10^{5}$ \\
Sampler & DDPM, $100$ steps; $x_0$ clipped to $[-1,1]$ \\
\bottomrule
\end{tabular}
\end{table}

\subsection{Goal-oriented navigation}
\label{app:agent}

We use the AGENT navigation environment of \citet{netanyahu2024ftligm} with its training, composition, and new-initial-state splits. An agent navigates to one of two objects, a target and a distractor, each with one of four colors and one of four shapes. The four training concepts name one attribute of the target (a red or yellow object, a bowl or a cube); the five held-out tasks bind two attributes (red bowl, yellow bowl, red cube, yellow cube, purple cone) and are each given by five demonstrations, with a distractor that shares the target's color or shape. The encoder is a three-layer MLP (hidden width $1024$) over the demonstration, pooled at stride $10$. The denoiser is a temporal U-Net with four resolutions (base width $128$, channel multipliers $(1,2,4,8)$, kernel size $5$) over action chunks of length $128$. In closed loop, the agent moves toward the planned state five steps ahead and replans from each new observation; an episode succeeds if the agent reaches the target before the distractor (Table~\ref{tab:agent-hp}).

\begin{table}[h]
\centering
\small
\caption{Goal-oriented navigation hyperparameters.}
\label{tab:agent-hp}
\begin{tabular}{ll}
\toprule
Encoder layers / hidden width / pooling stride & $3$ / $1024$ / $10$ \\
Number of concept latents $K$ / latent size $L$ & $2$ / $128$ \\
Denoiser base width / channel multipliers / kernel & $128$ / $(1,2,4,8)$ / $5$ \\
Action horizon & $128$ \\
Diffusion steps & $100$, cosine $\beta$ schedule, $\epsilon$-prediction \\
Loss & $\ell_2$ on $\epsilon$, action weight $10$ \\
Batch size & $32$, gradient accumulation $2$ (effective $64$) \\
Optimizer / learning rate & Adam, $2\times 10^{-4}$ \\
EMA decay / training steps & $0.995$ / $10^{6}$ \\
Sampler & DDPM, $100$ steps; $x_0$ clipped to $[-1,1]$ \\
\bottomrule
\end{tabular}
\end{table}

\subsection{LIBERO architecture and training}
\label{app:libero-arch}

\paragraph{Visual and demonstration encoders.} Each camera view has its own ResNet-18 or ResNet-50~\citep{he2016deep}, with batch normalization replaced by group normalization~\citep{wu2018group}, trained from random initialization (no ImageNet weights). Images are randomly cropped to $116\times116$ in training and center-cropped at evaluation; pooled features of each view are projected to a $128$-dimensional token, and tokens from two consecutive steps form the observation. The same observation encoder embeds the frames of the context demonstration; every tenth frame's features are flattened and passed through a three-layer MLP (hidden width $1024$) that outputs the task latent.

\paragraph{Denoiser.} The denoiser is the transformer of Diffusion Policy~\citep{chi2023diffusion} with $24$ layers, $16$ heads, and width $1024$ (attention dropout $0.3$, residual dropout $0.1$), with a causal mask over the action sequence and a single MLP projecting the conditioning (Table~\ref{tab:libero-full-hp}). We do not use classifier-free guidance.

\begin{table}[h]
\centering
\small
\caption{LIBERO hyperparameters (identical for every suite).}
\label{tab:libero-full-hp}
\begin{tabular}{ll}
\toprule
Demonstration encoder & MLP ($3$ layers, width $1024$), every tenth frame \\
Concept latents $K$ / latent size $L$ & $1$ / $256$ (full data), $128$ (few-shot) \\
Observation steps / action horizon / actions executed & $2$ / $16$ / $8$ \\
Denoiser layers / heads / width & $24$ / $16$ / $1024$ \\
Diffusion steps & $100$, squared-cosine schedule, $\epsilon$-prediction \\
Batch size & $64 \times 8$ accumulation (effective $512$) \\
Optimizer / weight decay & AdamW ($0.9$, $0.999$) / $0.05$ \\
Learning rate & $10^{-4}$, cosine schedule \\
Warmup steps & $1000$ (ResNet-18), $100$ (ResNet-50, fine-tuning) \\
Schedule length & $60$ epochs (ResNet-50), $200$ (ResNet-18) \\
Evaluated epoch (full data) & $19$ \\
EMA & power schedule, exponent $0.75$ \\
Sampler & DDIM, $10$ steps \\
Evaluation & $20$ rollouts per task, at most $520$ steps \\
\bottomrule
\end{tabular}
\end{table}

\section{Code, compute, and statistics}
\label{app:code-release}

\paragraph{Code.} We release code for training and evaluation at \url{https://github.com/DozenDucc/compositional-concept-inference}.

\paragraph{Compute.}
\label{app:compute}
Each COIN and baseline training run used one NVIDIA A100 40GB GPU. Inference with DDIM-$10$ takes about $430$\,ms per chunk of $8$ actions on an A100. Test-time optimization ran on A100 GPUs (Appendix~\ref{app:tto}). We fine-tuned $\pi_0$ with the official openpi code: full fine-tuning of the $\pi_0$ base checkpoint on LIBERO-80 for $20$ epochs ($375$k steps, batch size $32$, four GPUs, cosine learning rate with peak $2.5\times10^{-5}$, EMA $0.99$), followed by $30$k steps of held-out fine-tuning from the retained checkpoint (learning rate $10^{-5}$; at $50$ demonstrations we also ran a LoRA variant and report the better of the two).

\paragraph{Statistics.} Unless stated otherwise, LIBERO results are averages over tasks with $20$ rollouts per task and DDIM-$10$. Confidence intervals are $95\%$ cluster bootstraps over tasks and rollouts, and per-task comparisons use paired Wilcoxon or sign-flip permutation tests.

\end{document}